%% file: main.tex
\documentclass[11pt]{article}
\usepackage[preprint]{acl}
\usepackage{times}
\usepackage{latexsym}
\usepackage[T1]{fontenc}
\usepackage[utf8]{inputenc}
\usepackage{microtype}
\usepackage{inconsolata}
\usepackage{graphicx}
\usepackage{amsmath,amssymb}
\usepackage{float,array}
\usepackage{placeins,needspace,stfloats}
\usepackage{booktabs,tabularx,longtable}
\newcolumntype{Y}{>{\raggedright\arraybackslash}X}
\makeatletter
\let\inputtablerows\@@input
\makeatother
\newcommand{\notapp}{\textnormal{n/a}}
\floatstyle{ruled}
\newfloat{algorithm}{tbp}{loa}
\floatname{algorithm}{Algorithm}
\input{math_commands}
\hypersetup{
  pdftitle={Opinion-Target Memory: Connecting Opinions Across Long-Term Personal Experiences},
  pdfauthor={Xiaoyu Xu, Zeju Li, Qiang Xu}
}
\title{Opinion-Target Memory: Connecting Opinions\\Across Long-Term Personal Experiences}
\author{Xiaoyu Xu \quad Zeju Li \quad Qiang Xu$^{*}$ \\
  The Chinese University of Hong Kong \\
  \texttt{\{xyxu26,zjli24,qxu\}@cse.cuhk.edu.hk} \\
  $^{*}$Corresponding author}

\begin{document}
\maketitle
\begin{abstract}
\input{sections/0_abstract}
\end{abstract}
\input{sections/1_introduction}
\input{sections/2_related_work}
\input{sections/3_method}
\input{sections/4_experiments}
\FloatBarrier
\input{sections/5_conclusion}

\bibliography{references}
\clearpage
\appendix
\onecolumn
\raggedbottom
\input{sections/A_setup}
\input{sections/B_evaluation}
\input{sections/C_additional_experiments}
\FloatBarrier
\input{sections/D_reproducibility}
\input{sections/E_limitations}
\end{document}

%% file: math_commands.tex
\newcommand{\memorybank}{\mathcal{B}}
\newcommand{\sourceset}{\mathcal{S}}
\newcommand{\unitset}{\mathcal{U}}
\newcommand{\groupset}{\mathcal{G}}
\newcommand{\recordset}{\mathcal{R}}
\newcommand{\recordids}{\operatorname{recordIDs}}

%% file: sections/0_abstract.tex
Long-term personal memory must connect experiences that concern the same matter, even when they occur in different events or express diverging opinions. Such experiences share what they evaluate rather than what they say, so similarity to the question need not bring them together. We present a memory system organized around opinion targets: each target group carries a fixed, stance-neutral descriptor, while each occasion's opinion remains in a separate unit linked to its source records. An incremental writer associates opinions and related facts with shared targets, and an adaptive controller selects complete original records for a separate answering model. We also introduce CloneMem Plus, which revises all 1,187 English CloneMem questions and scores answer completeness and delivered-evidence coverage against the same source-grounded requirements. With the same answering model and source-text allowance, the system improves evidence coverage by 7.72 percentage points and multiple-choice accuracy by 4.87 points over flat hybrid retrieval, with higher coverage on each of the benchmark's ten synthetic histories. It delivers complete required evidence for 86.9\% of evidence-applicable questions, compared with at most 74.6\% for flat retrieval and three published memory systems.

%% file: sections/1_introduction.tex
\section{Introduction}
\label{sec:introduction}

\input{figures/overview}

A personal assistant that draws on a person's history must connect experiences that concern the same matter, even when they arise in different events, are worded differently, or express different opinions. A parent may first insist on choosing a daughter's major and later support her making that decision herself; describing how the parent's view developed requires both records. Longitudinal questions of this kind appear in CloneMem~\citep{hu2026clonemem} and in the reflective-memory tasks of RefMem-Bench~\citep{lin2026connecting}. These records share what they evaluate rather than what they say, so similarity to a question need not retrieve them together; which experiences a memory system delivers together depends on how it links them before any question is asked.

A central difficulty is deciding which experiences concern the same target. Different events can concern a daughter's autonomy, while a complaint about university tuition concerns a different aspect of the same educational topic. We use the established notion of an \emph{opinion target}, which separates the evaluated entity and aspect from the expressed sentiment~\citep{liu2015sentiment}; we call each judgment a person expresses about a target on one occasion an \emph{opinion}. For longitudinal memory, a target description also needs enough scope to distinguish different matters, and the writer must establish these associations from the records themselves, before seeing a future question. Attitude research draws the same line between the object of an attitude and the evaluative responses directed toward it~\citep{eagly2007advantages}, and autobiographical memory combines general knowledge about one's experiences with event-specific detail~\citep{conway2000construction}; our design links experiences through shared targets while keeping each opinion with its source context.

Existing systems already organize memory by aspects and preserve supporting history. Reflective Memory Management (RMM) merges summaries about the same aspect of personal information or experience while retaining the original dialogue~\citep{tan2025reflective}, and Hindsight maintains evolving opinions alongside facts and observations~\citep{latimer2026hindsight}. We instead separate the identity used to associate experiences from the opinions expressed about it. Each target descriptor is fixed at creation and states the evaluated matter without a stance; opinions are stored in separate source-linked units, and group membership grows as new opinions arrive. Because the descriptor encodes no stance, later opinions about the same matter, including opposing ones, can join the same group and be retrieved together, while each earlier opinion remains as recorded rather than being folded into an updated summary or opinion state.

The framework combines incremental writing with adaptive evidence selection (Figure~\ref{fig:overview}). The writer proposes units, retrieves historical candidates, and assigns opinions to existing or new target groups. It also links actions, outcomes, and context to targets, recording the cited evidence for each link. At query time, a controller selects groups and units using descriptions and summaries. Selected references are expanded to complete original records for a separate answering model (the reader). A parallel index supports direct retrieval of extracted and raw-text units, including information outside target groups.

Evaluating this design requires questions and reference evidence that capture the experiences being connected. CloneMem already tests longitudinal reasoning and measures semantic memory recall and answer quality~\citep{hu2026clonemem}. CloneMem Plus builds on this foundation with three design goals: align answer requirements with supporting records, assess changes and relationships across experiences, and align choice options with the same source-grounded criteria. Evidence repair aligns reference content and annotations within the original task; task extension adds source-supported relationships to the public question; option revision contrasts interpretations of the recorded experiences. The revised requirements provide a shared basis for assessing answer completeness and delivered-evidence coverage, alongside multiple-choice accuracy.

On CloneMem Plus, our framework covers 7.72 percentage points more required evidence than flat hybrid retrieval with the same reader and source-text allowance, with the largest gains on pattern and counterfactual questions. It delivers complete evidence for 86.90\% of evidence-applicable questions, compared with at most 74.63\% for the four baselines. The remaining shortfall lies mainly in answering: among positive-evidence requirements that its answers omit or misstate, the delivered records already provide sufficient support for 83.9\% of the resolved rubric weight.

Our contributions are:
\begin{itemize}
    \item An opinion-target memory representation that separates a stance-neutral target identity from occasion-level opinions, with prompted membership criteria and separate source-linked associations for related facts.
    \item An incremental writer and adaptive evidence-selection framework that connects opinions and related facts across experiences and restores their complete original records, alongside direct unit retrieval.
    \item CloneMem Plus: a requirement-level benchmark derived from English CloneMem that revises questions, evidence annotations, and answer options, with separate assessments of answer completeness, delivered evidence, and multiple-choice accuracy.
\end{itemize}

%% file: figures/overview.tex
\begin{figure*}[t]
    \centering
    \includegraphics[width=\textwidth]{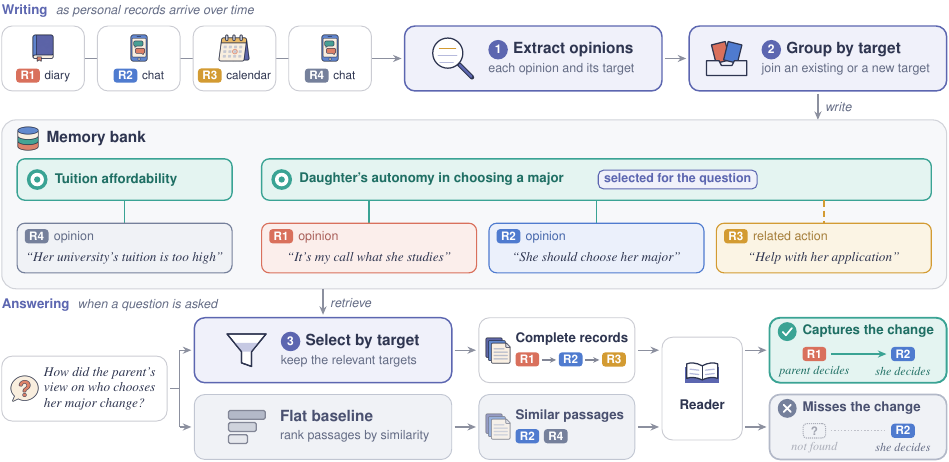}
    \caption{Overview of opinion-target memory. (1) As records arrive, the writer extracts each opinion with the target it concerns and (2) groups it under a fixed, stance-neutral target, so opinions from different records about the same matter are linked and a related action attaches through a dashed link, while every original record is kept. (3) For a question, the controller selects the relevant targets and passes their complete records, in time order, to a separate reader. For the same question and reader, a flat baseline that ranks passages by similarity returns R2 and R4 but not R1, whose wording differs from the question, so its answer misses the change in view.}
    \label{fig:overview}
\end{figure*}

%% file: sections/2_related_work.tex
\section{Related Work}
\label{sec:related}

\paragraph{Opinion targets and opinion memory.}
Opinion mining separates the entity and aspect being evaluated from sentiment, its holder, and time~\citep{liu2015sentiment}, and SemEval-2016 Task~5 operationalizes these distinctions through aspect categories, target expressions, and polarity~\citep{pontiki2016aspect}. DAM-LLM extends aspect-specific memory to personalized agents: new evidence updates a sentiment confidence profile and its accompanying summary and reasons~\citep{lu2025dynamic}. Hindsight separates world facts, experiences, and entity observations from an opinion network whose agent-formed beliefs carry confidence scores that evolve with new evidence~\citep{latimer2026hindsight}. Both designs maintain an aggregate opinion state. We instead keep each occasion's opinion, as expressed by the person in the records, in its own source-linked unit, and use the shared target only to connect these units.

\paragraph{Memory organization and consolidation.}
Agent memories manage context hierarchically~\citep{packer2023memgpt}, reflect over observation streams~\citep{park2023generative}, update stored memories with a forgetting mechanism~\citep{zhong2024memorybank}, extract salient facts and add, update, or delete them as conversations continue~\citep{chhikara2025mem0}, or maintain temporal knowledge graphs that keep a timeline of facts with their periods of validity~\citep{rasmussen2025zep}. RMM merges summaries about the same aspect of personal information or experience and retains the associated original dialogue~\citep{tan2025reflective}, so incoming content changes the summary that represents the memory. A-Mem evolves linked notes~\citep{xu2025amem}, AssoMem uses associative clues~\citep{zhang2025assomem}, DPCM maintains revision chains and higher-level schemas~\citep{fei2026memory}, MindMemOS combines entity--property--time structure with provenance~\citep{liang2026mindmemos}, MemWeaver integrates graph, experience, and passage memories~\citep{ye2026memweaver}, and CogMem distinguishes attributed claims and facts with evidence-grounding operations~\citep{liao2026reconstruction}. In our representation, the target descriptor stays fixed while opinions and associated facts accumulate in member units: a new opinion extends membership, and an explicit correction revises the unit it corrects.

\paragraph{Grouping and structured retrieval.}
CLAG assigns memories to semantically coherent clusters, updates profiles that summarize their members, and filters clusters before retrieving members~\citep{roh2026clag}. HiGMem organizes dialogue turns into events and filters turns within the retrieved events~\citep{cao2026higmem}. Our groups are keyed to an opinion target rather than a topic cluster or an event: membership requires source-supported correspondence in the evaluated referent, aspect, and scope, and the descriptor is not revised as members accumulate. Structured retrieval more broadly organizes corpora into knowledge graphs~\citep{gutierrez2024hipporag} or recursive summary trees~\citep{sarthi2024raptor}. Deciding incrementally whether two opinions concern the same target is related to cross-document coreference~\citep{bagga1998entity}, applied here to opinion targets rather than entity mentions.

\paragraph{Adaptive retrieval and evaluation.}
Our controller belongs to methods that interleave retrieval with reasoning~\citep{trivedi2023interleaving,yao2023react} or decide when to retrieve~\citep{asai2024selfrag}. MRAgent interleaves reasoning with exploration and pruning of an associative graph~\citep{ji2026reconstructed}. REMIND combines question-conditioned evidence grounding with abstraction-oriented supervision~\citep{lin2026connecting}, and \citet{qin2026changing} learn when and what to retrieve for changing preferences. Our controller selects from group descriptions and unit summaries, while original text participates in ranking and is restored for the reader. Long-term memory benchmarks test knowledge updates and multi-session reasoning~\citep{wu2025longmemeval}, evolving user profiles~\citep{jiang2025know}, and longitudinal reasoning over personal histories~\citep{hu2026clonemem}. For scoring, nugget-based evaluation assesses summary content units~\citep{nenkova2004evaluating}, FActScore measures the proportion of supported atomic facts~\citep{min2023factscore}, and RAGChecker separates retriever claim recall from generator context utilization~\citep{ru2024ragchecker}. CloneMem Plus applies a comparable separation to personal memory, judging answer completeness and delivered-evidence coverage against the same source-grounded requirements.

%% file: sections/3_method.tex
\section{Method}
\label{sec:method}

Given a stream of personal records, an incremental writer constructs memory from each available prefix. A query-time controller selects original records for a separate answering model without modifying the stored memory (Figure~\ref{fig:overview}).

\subsection{Representation and Membership}
\label{sec:representation}

Let $\memorybank_t=(\sourceset_t,\unitset_t,\groupset_t)$ denote the memory after processing the first $t$ input windows. $\sourceset_t$ stores original evidence, $\unitset_t$ stores memory units, and $\groupset_t$ stores memory groups. The document adapter, which handles text records such as diary entries, messages, and calendar entries, partitions each record into nonoverlapping \emph{source atoms}; each atom identifies its original record and character interval.
Units cite these atom identifiers, linking each extracted description to the cited text.

A group $g=(d_g,M_g)$ contains a natural-language target descriptor $d_g$ and a set $M_g$ of member units, each associated with $g$ through an opinion facet, a related-fact link, or both; the type of each association is retained. Following the opinion-target distinction~\citep{liu2015sentiment}, $d_g$ identifies the referent and aspect being evaluated, independently of the expressed stance. Scope distinguishes matters such as autonomy in choosing a major versus autonomy in daily routines. General wording such as ``her autonomy'' can match the major-choice target when its source context identifies that decision. A decision or event belongs in the descriptor when it defines the matter being evaluated. Referent, aspect, and scope guide interpretation of the descriptor rather than forming separately stored fields.

We keep each group's descriptor fixed to name its target across successive writes. If $\tau_g$ is the creation step, $d_g^{(t)}=d_g^{(\tau_g)}$ for every $t\geq\tau_g$. New opinions are stored in member units, and the writer determines their associations from source context and retrieved candidate groups.

A unit $u=(s_u,E_u,F_u,L_u)$ contains a summary $s_u$, its source identifiers $E_u$, opinion facets $F_u$, and related-fact links $L_u$. The target's \emph{aspect} is the dimension being evaluated; a \emph{facet} records a particular opinion on that dimension, including the reaction and its target-group associations. One unit can contain several facets with different targets. Units are divided according to their content and supporting sources, so one unit need not correspond to an entire experience. Ordinary facts can have no opinion facets. Each unit also records whether its interpretation requires direct reading of its sources, whether it is active, and the version it replaces, if any (Section~\ref{sec:writing}). Facets describe opinions held by the owner of the history; statements by other people are attributed to their speakers in unit summaries rather than recorded as the owner's opinions.

The association prompt requires source-supported correspondence in referent, aspect, and necessary scope. Events and attitudes can differ; shared people, topics, or emotions alone do not establish a match. Each facet attaches to supported visible targets, creates a target when its identity is clear and no visible target matches, or remains ungrouped. Multiple associations require separate support. These semantic decisions are made by the language model from current records and retrieved history.

Related facts receive separate links $l=(g,\rho,B_l)$, where $\rho$ is \emph{action}, \emph{outcome}, or \emph{context}, and $B_l$ contains any additional source identifiers needed to support the relationship. The references for a link comprise $E_u\cup B_l$, separating citations for the unit from additional citations for its association. Facts can also remain ungrouped. New groups are created through opinion facets; a factual link alone cannot create one. Roles describe how a fact relates to the target's experience; neither the group score (Eq.~\ref{eq:group_score}) nor evidence restoration (Eq.~\ref{eq:restoration}) depends on them.

\paragraph{Membership example.}
In Figure~\ref{fig:overview}, ``It's my call what she studies'' and ``She should choose her major'' express opposing opinions on the daughter's autonomy in that decision and can share a target. ``Her university's tuition is too high'' evaluates affordability and belongs to a different target despite the common educational topic. A plan to help with her application can receive an \emph{action} link when the cited context connects it to the autonomy-related experience. The action alone establishes neither stance. Thus, opinion membership and factual association express different relations to the same target.

\subsection{Incremental Writing}
\label{sec:writing}

The writer uses two language-model stages separated by retrieval over committed history, without access to future questions or reference answers. The document adapter uses body windows of at most 1,024 tokens, including up to 200 same-record overlap tokens. Each stage returns at most 12 extracted units per window. These window budgets count body text with the \texttt{o200k\_base} tokenizer and exclude prompts, metadata, and retrieved history. Overlap text provides context only: each returned unit must contain a substantive new fact, opinion, or correction supported by the window's new atoms, and statements merely repeated in the overlap are omitted.

\paragraph{Propose units.}
The first stage extracts summaries, their source sets, and any opinion facets. For each facet, it proposes both the concrete opinion and a target description without the current attitude. The prompt asks the model to infer opinions only when supported by wording and context, preserve conditions and negation, and distinguish plans from completed actions. The stage also extracts facts that express no opinion and flags units whose interpretation requires their original context for direct source reading.

\paragraph{Retrieve historical candidates.}
Two retrieval routes rank historical groups. Target descriptions query group cards containing descriptors and source snippets; unit summaries query the original text and summaries of associated units, then map hits to their groups. Ranked lists are interleaved across queries and routes. Groups linked to sources shared with the current window also enter the merged order.

The writer presents at most $k_w$ distinct groups, reserving a first-choice candidate for each draft unit while capacity remains and filling remaining slots from the merged ranking. Each selected group supplies its descriptor and a representative active member with original supporting text. Appendix~\ref{app:writer_allocation} specifies the reservation and representative-selection rules.

\paragraph{Associate and commit.}
The second stage receives the draft together with current and retrieved original sources. The model revises the units and determines their target-group associations, creating groups for newly identified targets. It independently records factual links and their supporting evidence. New opinions, decisions, and outcomes, including opinions that differ from earlier ones, are stored as separate units linked to the same targets. A revision is reserved for a later statement that clarifies the referent of the same earlier statement, supplies a necessary condition, or explicitly corrects it, and requires all group associations of the revised unit to be visible. The replacement cites both the earlier sources and the new clarification or correction. Earlier sources retain the statement's history; the new record grounds its corrected interpretation. A version link preserves the preceding unit, which is removed from active membership. The writer does not merge, split, or delete groups.

Before committing, the program validates the output schema, source and group identifiers, association actions, and revision constraints. Group descriptors remain fixed throughout this process. Every source atom also receives an ungrouped raw-text unit, retained alongside extracted units and indexed for direct retrieval.

\subsection{Search and Original Evidence Delivery}
\label{sec:search}

For a question $q$, let $\sigma(q,x)$ be cosine similarity between its embedding and the embedding of text $x$. Let $A_g\subseteq M_g$ be the active members of group $g$. Let $R_g$ contain the original records cited by these members or their factual links to $g$. The dense group score is
\begin{equation}
s_{\mathrm{dense}}(q,g)=
\frac{\sigma(q,d_g)+\bar{s}_g(q)+\bar{r}_g(q)}{3},
\label{eq:group_score}
\end{equation}
where $\bar{s}_g$ averages up to the three highest similarities to member summaries, and $\bar{r}_g$ does the same for original texts in $R_g$. Reciprocal rank fusion combines this ranking with BM25 over the group description and member summaries~\citep{cormack2009reciprocal}, using equally weighted reciprocal ranks $1/(60+r)$. Ranks start at one, ties receive their mean rank, and nonpositive BM25 scores contribute zero. Equal fused scores are ordered by identifier.

A parallel search ranks active units by the same dense--BM25 fusion, using each unit's source text, summary, and facet descriptions. It includes both extracted units and the raw-text units created for every source atom.
The retrieval representation therefore combines the fixed target descriptor with accumulating unit content and original evidence.

Units with identical original-source sets form bundles, since selecting any one of them delivers the same originals. Algorithm~\ref{alg:search} tracks pending queries $P$, whole-group selections $W$, and retained bundles $Z$. Each query retrieves up to $k_g=32$ candidate groups and $k_u=4$ direct units. The controller identifies information needs and routes groups from their descriptions alone. Its prompt assigns \emph{whole} when a description identifies a concrete event, action, or change whose entire scope answers a requested aspect; broader or uncertain relevance goes to \emph{inspect}, and no plausible contribution to \emph{skip}. A target scoped to one decision can meet the whole criterion. An ongoing autonomy target that may contain evidence about one application episode requires inspection of its members.

Whole-group decisions include the originals linked to active members; inspect decisions admit members for summary selection alongside direct hits. Units linked only through facts participate in both routes and contribute to the group score in Eq.~\ref{eq:group_score}. Among admitted candidates, raw-text units and units designated for direct source reading automatically retain their source bundles; the controller judges the remaining bundles from summaries.

Additional queries address concrete evidence gaps exposed by observed descriptions or summaries. Execution ends when all queued queries and candidate decisions have been processed. The procedure terminates on a finite bank: each query string runs at most once, each group is routed at most once, and a dropped bundle is reopened only when a previously unseen unit is admitted. Every controller call after planning therefore resolves decisions created by newly seen groups or units, so the number of calls is bounded by the size of the bank; $k_g$ and $k_u$ set per-query candidate counts.

Let $\unitset^\star$ denote the units represented by whole-group and retained-bundle decisions. The original-record identifiers selected from these units are
\begin{equation}
\recordset^\star =
\recordids\!\left(
\bigcup_{u\in\unitset^\star}
\left[E_u \cup \bigcup_{l\in L_u} B_l\right]
\right),
\label{eq:restoration}
\end{equation}
where $\recordids$ maps source atoms to original records and removes duplicate identifiers. Selecting a unit restores its own evidence and the supporting sources of all its factual links, regardless of the retrieval route. The document adapter checks that stored character intervals reconstruct each selected record exactly. The reader receives the complete selected records without truncation, ordered by their original record timestamps, together with the question. The group description guides access to the evidence; the original records supply the text used to answer.

\input{algorithms/search}

\subsection{CloneMem Plus Benchmark}
\label{sec:protocol}

CloneMem provides longitudinal tasks over generated personal histories, semantic memory scores, and answer-level evaluation~\citep{hu2026clonemem}. We revisit the alignment between its questions, reference answers, and source evidence. Semantic recall can recognize alternative sources for an annotated point, but its coverage target remains the reference points. Trajectory understanding also depends on which stages and relationships the public question requires. Multiple-choice alternatives should distinguish interpretations of the recorded experiences under the same answer requirements. These considerations motivate revisions to evidence annotations, task scope, and answer options before defining the evaluation criteria.

CloneMem Plus defines a full-release evaluation over the 1,187 English CloneMem question identifiers from ten personas, pairing each original task with a revised question and source-grounded requirements. For each persona, a shared source archive supports the questions and their evidence annotations. Each revised question remains linked to its original question, persona, and cutoff, with the changes recorded. Source review determines record eligibility, excludes non-record artifacts, and establishes availability from metadata and temporal cues. Exclusions and availability adjustments are logged with supporting source spans; retained records keep their original texts and identifiers. Each question uses this archive restricted to its cutoff.

\emph{Evidence repair} corrects reference content and supporting annotations within the original question's requested scope. \emph{Task extension} adds reasoning requirements supported by the history and explicitly requests them in the revised question. CloneMem Plus classifies 319 question revisions as evidence repairs and 868 as task extensions. Revision follows the question type: trajectory tasks ask how a view develops, pattern tasks ask what recurs, and causal or comparative tasks ask for the relevant relationships. Both revision types retain the question's core target and cutoff and record the rationale for changes. Each added requirement corresponds to an explicit information need in the public question. Facts and hypothetical conditions already supplied by the question are recorded as given premises and receive no separate completeness or evidence-coverage credit. Temporal and topical anchors locate experiences; the scored requirements specify the information to recover or infer from the records.

For each required point, annotations specify acceptance conditions, source spans, and sufficient-evidence alternatives. All components within an alternative are jointly required, while different alternatives provide interchangeable support. Reference construction combines LLM drafting, separate-context source review, and programmatic source-span and temporal checks. LLM reviewers first answer the public task from eligible records without seeing the proposed reference. A separate review checks the reference requirements, each evidence alternative, and the options against the sources; disputed points receive a further source-based review. Evaluation annotations are kept separate from the inputs to the memory writer and answering model. The benchmark supports both multiple-choice and open-ended questions; open-ended evaluation presents the question without answer options.

Option revision contrasts accounts of specific events, their order, and their interpretation. Source review checks that the keyed choice satisfies the answer requirements and identifies the mismatches or omissions in competing choices. Alternatives are also checked for comparable plausibility, specificity, and wording. Appendix~\ref{app:worked_examples} presents a condensed question-revision example and a worked example using its fixed scoring subitems.

Let $K_q$ be a question's required points, $K_q^+\subseteq K_q$ the points scored for positive evidence, $a$ an open-ended answer, and $D$ the delivered memory. Positive evidence means recorded support, irrespective of sentiment. The rubric assigns this distinction at the required-point level: required points labeled \emph{insufficiency} are assessed for completeness only. With fixed requirement criteria $\Phi_q$, we assess answer completeness $C$ and delivered-evidence coverage $\mathrm{MR}^{+}$ as
\begin{equation}
\begin{aligned}
C_q &= \frac{\sum_{k\in K_q}c_k(a;\Phi_q)}{|K_q|},\\
\mathrm{MR}^{+}_q &= \frac{\sum_{k\in K_q^+}m_k(D;\Phi_q)}{|K_q^+|}.
\end{aligned}
\label{eq:evaluation}
\end{equation}
Each required point $k$ has a fixed, nonempty set of necessary subitems $J_k$. Partial credit is defined by
\begin{equation}
c_k=\frac{\sum_{j\in J_k}c_{kj}}{|J_k|},\qquad
m_k=\frac{\sum_{j\in J_k}m_{kj}}{|J_k|},
\label{eq:subitem_credit}
\end{equation}
where $c_{kj}=1$ when the answer correctly expresses the source-grounded subitem, and $m_{kj}=1$ when $D$ supplies sufficient evidence for it. Each required point retains equal weight regardless of its number of subitems. Separate completeness and coverage judgments use the same fixed criteria. Completeness receives the answer; coverage receives the delivered memory. Annotated alternatives describe sufficient support, and semantic judgment also admits other sufficient evidence. Coverage thus measures whether the delivered content suffices to establish each requirement. Appendix~\ref{app:grading} specifies judge inputs and aggregation.

Unresolved judgments remain in the denominator and receive zero credit in the reported scores; crediting them instead gives the corresponding unresolved-as-met scores. Zero denominators are marked not applicable. We also report whole-question rates $C_{\mathrm{all}}$ and $\mathrm{MR}^{+}_{\mathrm{all}}$, which credit a question only when $C_q=1$ or $\mathrm{MR}^{+}_q=1$, respectively; an unmet or unresolved subitem from any connected experience fails the question. Each metric averages applicable questions within a persona and then across personas. Multiple-choice answers receive option accuracy. These measures distinguish expressed answer content, available evidence, and option selection.

%% file: algorithms/search.tex
\begin{algorithm}[htbp]
\caption{Adaptive evidence selection}
\label{alg:search}
\small
\begin{tabular}{@{}r@{\ }>{\raggedright\arraybackslash}p{0.92\columnwidth}@{}}
\multicolumn{2}{@{}l@{}}{\textbf{Input:} question $q$, memory $\memorybank$, per-query $k_g,k_u$}\\
\multicolumn{2}{@{}l@{}}{\textbf{Output:} complete original records $D$}\\
1 & Initialize query queue $P$ and selections $W,Z$ to empty.\\
2 & Retrieve the top-$k_g$ groups and top-$k_u$ units for $q$; admit the direct units.\\
3 & Plan information needs; \textsc{Route} the initial groups.\\
4 & Enqueue in $P$ the distinct unseen queries for the needs and further searches.\\
5 & \textbf{While} queries or candidate decisions remain:\\
6 & \leftskip=1em\relax\textbf{If} $P\ne\emptyset$:\\
7 & \leftskip=2em\relax Run and remove all $P$ queries; add unseen groups among each query's top-$k_g$ hits and admit its top-$k_u$ units.\\
8 & \leftskip=1em\relax\textbf{Else if} unrouted groups remain:\\
9 & \leftskip=2em\relax\textsc{Route} the pending groups; enqueue the distinct unseen queries returned.\\
10 & \leftskip=1em\relax\textbf{Else}:\\
11 & \leftskip=2em\relax Automatically retain pending bundles that contain an admitted raw-text unit or a unit flagged for direct source reading.\\
12 & \leftskip=2em\relax Decide \emph{keep}/\emph{drop} for the remaining pending bundles from summaries; update $Z$ and enqueue the distinct unseen queries returned.\\
13 & \textbf{Return} $D$: the originals of $W$ and $Z$ restored by Eq.~\ref{eq:restoration}, ordered by record timestamps.\\
\end{tabular}
\par\smallskip\noindent
\textsc{Route} uses group descriptions: \emph{whole} adds the group to $W$; \emph{inspect} admits its members; \emph{skip} admits none. Mark every routed group processed.
Bundles whose records are already covered by $W$ need no separate decision.
Admitting a previously unseen unit reopens its bundle if that bundle was dropped; bundle judgments use the admitted unit summaries.
\end{algorithm}

%% file: sections/4_experiments.tex
\section{Experiments}
\label{sec:experiments}

We ask whether the system retrieves the information needed to answer questions about a personal history, whether the reader expresses that information in its answer, and which parts of memory construction and retrieval account for the observed differences. CloneMem Plus assesses evidence and answers against the same requirements. Three external evaluations test how these comparisons change under other task definitions.

\subsection{Experimental Setup}
\label{sec:exp_setup}

\paragraph{Benchmarks.}
The main evaluation uses all 1,187 CloneMem Plus questions across ten personas, with paired open-ended and multiple-choice tasks. External evaluations use fixed sets of 278 original CloneMem questions from three personas~\citep{hu2026clonemem}, 300 LoCoMo questions from five conversations~\citep{maharana2024evaluating}, and 300 ES-MemEval QA questions from six personas~\citep{chen2026esmemeval}. LoCoMo includes 232 answerable and 68 adversarial questions. The component study uses all 295 CloneMem Plus questions from three selected personas. Sensitivity tests use 50 questions per persona. Appendix~\ref{app:setup} specifies the sets and temporal boundaries.

All methods receive the same public questions and eligible histories within each comparison. Memory construction follows source availability, and each query accesses its corresponding history prefix. CloneMem Plus retrieval uses the option-free question. The two answer formats share the retrieved evidence. Within CloneMem Plus, only the multiple-choice reader receives the options.

\paragraph{Baselines.}
Flat combines dense and BM25 retrieval over source passages. Mem0~\citep{chhikara2025mem0} extracts and updates a searchable fact memory. MRAgent~\citep{ji2026reconstructed} constructs a searchable memory and uses a tool-using agent to retrieve evidence and produce its open-ended answer. HiGMem~\citep{cao2026higmem} retrieves events and selects relevant turns from their members. Flat, Mem0, and our framework use a shared final reader. Flat uses our framework's per-question content budget. Mem0 uses this budget on CloneMem Plus and ES-MemEval, retrieves linked source records on original CloneMem, and retrieves dated facts from both speakers on LoCoMo. MRAgent retains its native retrieval budget. On CloneMem Plus, we adapt HiGMem to match our framework's delivered source-body token count for each question. The external tasks use native HiGMem retrieval lengths. Appendix~\ref{app:adapters} gives the configurations.

\begin{table*}[t]
\centering
\small
\setlength{\tabcolsep}{4pt}
\begin{tabular*}{\textwidth}{@{\extracolsep{\fill}}lrrrrrrr@{}}
\toprule
& \multicolumn{5}{c}{Quality (\%)} & \multicolumn{2}{c}{Recorded LLM tokens} \\
\cmidrule(lr){2-6}\cmidrule(lr){7-8}
Method & $C$ & $\mathrm{MR}^{+}$ & MCQ & $C_{\mathrm{all}}$ & $\mathrm{MR}^{+}_{\mathrm{all}}$ & Write (M) & Search (k) \\
\midrule
\inputtablerows tables/main_results_rows.tex
\bottomrule
\end{tabular*}
\caption{CloneMem Plus results. Quality is averaged within persona and then across ten personas. HiGMem matches the delivered source-body token count of our framework for each question. Bold marks the highest displayed score for each quality metric, including ties. $C_{\mathrm{all}}$ and $\mathrm{MR}^{+}_{\mathrm{all}}$ give the share of questions whose answer or delivered memory meets every scored subitem (Section~\ref{sec:protocol}). $C$, $C_{\mathrm{all}}$, and MCQ use 1,187 questions; $\mathrm{MR}^{+}$ and $\mathrm{MR}^{+}_{\mathrm{all}}$ use 1,127. Write is mean construction usage per persona, and Search is mean usage per question. Usage includes recorded responses and reused dependencies. Appendix~\ref{app:accounting} reports answer-stage usage and defines the accounting.}
\label{tab:clonemem_main}
\end{table*}

\paragraph{Models and metrics.}
All configurations use the \texttt{gpt-6-luna} model profile, with reasoning disabled for construction, retrieval controllers, and answering. Semantic judges use medium reasoning. Dense retrieval uses Qwen3-Embedding-0.6B. Our reference candidate capacities are $(k_w,k_g,k_u)=(16,32,4)$.

CloneMem Plus reports answer completeness $C$, delivered-evidence coverage $\mathrm{MR}^{+}$, and MCQ accuracy, together with the whole-question rates $C_{\mathrm{all}}$ and $\mathrm{MR}^{+}_{\mathrm{all}}$. Each semantic judgment uses fixed requirement subitems and the unresolved-label convention in Appendix~\ref{app:grading}. Each metric averages applicable questions within a persona and then weights personas equally. External results use question means under the original task rubrics. On original CloneMem we report MCQ accuracy. We do not report its 0--3 answer-consistency rating: the judge sees only the annotated memory statements and can assign zero to a whole answer that adds details absent from them, which makes the rating sensitive to answer length (Appendix~\ref{app:external_metrics}). LoCoMo separates answerable F1 from two-option abstention accuracy on adversarial questions. ES-MemEval reports token F1, BERTScore F1~\citep{zhang2020bertscore}, and its 0--2 QA rating. Model profiles and scoring details appear in Appendices~\ref{app:configuration} and~\ref{app:external_metrics}.

\input{figures/type_analysis_figure}

\subsection{Main Results}
\label{sec:overall}

\paragraph{Requirement-level memory evaluation.}
Our framework has the highest evidence coverage overall (94.85\%, Table~\ref{tab:clonemem_main}) and in six of seven original question types (Figure~\ref{fig:type_analysis}). MRAgent is the closest baseline overall at 87.49\%. Source-body-matched HiGMem reaches 84.69\%, a paired difference of 10.16 points (95\% interval $[8.39,11.94]$). Our framework also delivers complete evidence ($\mathrm{MR}^{+}_{\mathrm{all}}$) for 86.90\% of evidence-applicable questions, compared with 74.63\% for HiGMem, 74.07\% for Flat, 71.19\% for MRAgent, and 30.61\% for Mem0, and its answers meet every requirement ($C_{\mathrm{all}}$) for 43.27\% of questions, compared with at most 36.61\% for the baselines. Completeness is 75.55\% for our framework and 67.80\% for HiGMem.

Across the 1,127 evidence-applicable questions, both the delivered evidence and the answer fall short for only 4.06\% of positive-evidence subitem weight with our framework, compared with 10.89\% with Flat. Among subitems omitted or misstated in our framework's answers, 83.9\% of the resolved positive-evidence weight had sufficient support in the delivered records (Appendix~\ref{app:joint}).

At the same source-text allowance and with the same reader, Flat reaches 87.13\% coverage and 68.50\% completeness. MRAgent comes closest on MCQ accuracy at 96.15\%, compared with 96.76\% for our framework. Appendix~\ref{app:primary_comparisons} gives the paired differences for all four baselines.

\paragraph{Question types.}
MRAgent leads coverage on the 59 evidence-applicable questions in the original unanswerable category, with 88.79\% compared with 86.55\% for our framework and 70.36\% for HiGMem. The framework's largest coverage gains over Flat occur on pattern and counterfactual questions (11.20 and 11.13 points). MRAgent has the highest MCQ accuracy in four categories, and HiGMem and our framework tie on inference (Figure~\ref{fig:type_analysis}).

\begin{table}[!t]
\centering
\footnotesize
\setlength{\tabcolsep}{3pt}
\begin{tabular*}{\columnwidth}{@{\extracolsep{\fill}}lcccccc@{}}
\toprule
& CloneMem & \multicolumn{2}{c}{LoCoMo} & \multicolumn{3}{c}{ES-MemEval} \\
\cmidrule(lr){2-2}\cmidrule(lr){3-4}\cmidrule(lr){5-7}
Method & MCQ & F1 & Abst. & F1 & BERT & Judge \\
\midrule
\inputtablerows tables/external_rows.tex
\bottomrule
\end{tabular*}
\caption{External-task results on the same questions for all five methods: 278 original CloneMem, 300 LoCoMo, and 300 ES-MemEval QA questions. Bold marks the best value in each column, including ties. The judge rating retains its native 0--2 scale. All other scores are percentages. LoCoMo F1 uses 232 answerable questions. Abst.\ measures two-option accuracy on 66 adversarial questions. Two items offer equivalent abstentions as both options. Appendix~\ref{app:locomo} reports the original 68-item scores. Flat, Mem0, and our framework share a final reader. HiGMem uses task-specific answering prompts and MRAgent uses native adaptive answering.}
\label{tab:external_main}
\end{table}

\paragraph{External benchmarks.}
On ES-MemEval, our framework has the highest mean scores on all three reported metrics (32.06 F1, 58.76 BERTScore, and a 1.570/2 judge rating; Table~\ref{tab:external_main}), although each paired interval against the strongest other system includes zero (Appendix~\ref{app:primary_comparisons}). On original CloneMem, it matches MRAgent's 88.49\% MCQ accuracy and exceeds Flat and Mem0 by 6.83 and 25.90 points.

On LoCoMo, MRAgent achieves the highest answerable F1, 59.55, closely followed by HiGMem at 59.19. Flat and our framework reach 54.84 and 53.14. Mem0 reaches 48.61 answerable F1 and has the highest two-option abstention accuracy (84.85\%). Appendix~\ref{app:locomo} gives the category breakdown. In paired comparisons with MRAgent, the F1 difference for our framework is $-6.41$ points on answerable LoCoMo questions and $+4.85$ on ES-MemEval QA (Appendix~\ref{app:primary_comparisons}).

\subsection{Ablations and Reading Strategies}
\label{sec:mechanisms}

Reading variants reuse the reference writer bank on the same 295 questions. UnitAgent32 uses a unit-only controller and admits up to 32 direct-unit candidates per query. GroupRAG retrieves target groups once and expands their sources. UnitRAG retrieves units once and expands their sources. Both static variants use the full system's per-question original-text target, retaining complete records and the resulting record-level overshoot. UnitAgent32 and the full system retain their natural evidence output.

\begin{table}[!t]
\centering
\small
\setlength{\tabcolsep}{2.5pt}
\begin{tabular*}{\columnwidth}{@{\extracolsep{\fill}}lcccrrr@{}}
\toprule
& \multicolumn{3}{c}{Access} & \multicolumn{3}{c}{Quality (\%)} \\
\cmidrule(lr){2-4}\cmidrule(lr){5-7}
Variant & G & S & D & $C$ & $\mathrm{MR}^{+}$ & MCQ \\
\midrule
\inputtablerows tables/reading_rows.tex
\bottomrule
\end{tabular*}
\caption{Reading strategies on 295 questions. The five memory-unit variants share a writer bank. The first two rows hold the direct-unit limit at four candidates per query. G denotes group access, S denotes LLM-guided selection, and D denotes direct-unit access. Coverage has 277 applicable questions. The last row is the Flat baseline from the main run on the same questions and source-text allowance.}
\label{tab:mechanisms}
\end{table}

\paragraph{Adaptive evidence selection.}
The full system improves coverage over GroupRAG and UnitRAG by 11.30 and 3.06 points, with corresponding MCQ gains of 8.91 and 2.02 points (Table~\ref{tab:mechanisms}). With the same source-text target, UnitRAG exceeds Flat's coverage (86.98\%) by 5.29 points.

Adaptive selection over the same writer bank also performs well without group access when the controller inspects up to 32 units per query: UnitAgent32 reaches 95.46 coverage, while the full system has 1.40 points higher MCQ accuracy. On the 33 trajectory questions, which ask how a view develops and therefore need a sequence of records about the same matter, the full system delivers complete evidence for 89.53\% of questions, compared with 77.46\% for UnitAgent32 (Table~\ref{tab:trajectory}). With direct access held to four candidates per query, removing the group route lowers coverage from 95.33 to 79.50. In a repeated full-system execution, the full retrieval process reaches 96.47 coverage, compared with 91.66 for a single unit ranking matched to that execution's source-text budget, a 4.80-point gain (paired 95\% interval $[2.41,7.32]$). Appendix~\ref{app:reading_controls} gives both controls.

\paragraph{Writing association.}
We remove either target-description queries or unit-summary queries during historical candidate retrieval, keeping $k_w=16$ and the association prompt fixed. Each variant rebuilds its memory bank and uses the reference reader. Target-only retrieval lowers both coverage and MCQ accuracy. Summary-only retrieval differs from the reference writer by $+0.33$ coverage and $-1.23$ MCQ points (Table~\ref{tab:routes}). On these three histories, removing the summary-query route produces the larger drop in coverage.

\begin{table}[!htbp]
\centering
\small
\begin{tabular*}{\columnwidth}{@{\extracolsep{\fill}}lrrr@{}}
\toprule
Writer routes & $C$ & $\mathrm{MR}^{+}$ & MCQ \\
\midrule
\inputtablerows tables/writer_rows.tex
\bottomrule
\end{tabular*}
\caption{Writer-route ablations on 295 questions. Each single-route variant rebuilds the bank at $k_w=16$.}
\label{tab:routes}
\end{table}

\paragraph{Evidence and answer completion.}
The paired subitem judgments reveal a remaining gap between evidence delivery and answer completion. On the 277 evidence-applicable questions in the component cohort, the full system delivers sufficient evidence but omits or misstates the corresponding point for 21.71\% of subitem weight. The fraction with neither sufficient evidence nor a complete answer is 3.62\%, compared with 14.46\% for GroupRAG and 6.34\% for UnitRAG. Appendix~\ref{app:joint} reports the joint outcomes for both the main and component cohorts.

\subsection{Candidate-Budget Sensitivity}
\label{sec:sensitivity}

We change one capacity at a time around $(16,32,4)$ on a fixed 150-question set. Writer-capacity changes rebuild the bank. Query-capacity changes reuse it. Table~\ref{tab:sensitivity} shows that removing direct-unit admission ($k_u=0$) reduces coverage from 95.26 to 90.35 and MCQ accuracy from 97.33 to 94.67. Direct access therefore complements the group route. The other tested capacities produce smaller, non-monotonic coverage differences. Coverage peaks at 96.41 with $k_g=48$, while MCQ accuracy peaks at 98.67 with $k_w=8$. Among the six alternative settings, $k_u=8$ has the highest completeness (74.25).

\begin{table}[!htbp]
\centering
\small
\begin{tabular*}{\columnwidth}{@{\extracolsep{\fill}}lrrr@{}}
\toprule
Setting & $C$ & $\mathrm{MR}^{+}$ & MCQ \\
\midrule
\inputtablerows tables/sensitivity_rows.tex
\bottomrule
\end{tabular*}
\caption{Single-factor sensitivity on 150 questions, with reference $(k_w,k_g,k_u)=(16,32,4)$. Coverage has 142 applicable questions. Evidence output follows each configuration's natural selection.}
\label{tab:sensitivity}
\end{table}

\subsection{Resource Usage}
\label{sec:resources}

Table~\ref{tab:clonemem_main} reports memory construction and evidence search; Table~\ref{tab:resources} in Appendix~\ref{app:accounting} adds answer generation, input/output components, and delivered-content lengths. Final input measures the entire terminal QA request, including instructions and memory. Flat incurs no LLM search calls; Mem0 incurs extraction and update calls during construction. MRAgent uses a tool loop before its terminal QA request.

On CloneMem Plus, the framework records 87.997k search tokens per question and 22.859M construction tokens per persona. Its terminal QA input averages 38.960k tokens, close to Flat's 39.825k. Both deliver an average of 34.549k source-body tokens. The coverage gain over Flat is obtained at similar reader input length, with additional construction and search computation.

HiGMem records 7.372M construction tokens per persona and 144.107k search tokens per CloneMem Plus question. Its mean terminal QA input is 46.196k tokens at the same 34.549k source-body length as our framework. The turn format, metadata, and retained context summaries account for the extra memory tokens. On LoCoMo, HiGMem and MRAgent reach similar answerable F1 scores (59.19 and 59.55) with different final input lengths, 0.587k and 11.892k tokens, respectively.

%% file: figures/type_analysis_figure.tex
\begin{figure*}[!b]
\centering
\includegraphics[width=\textwidth]{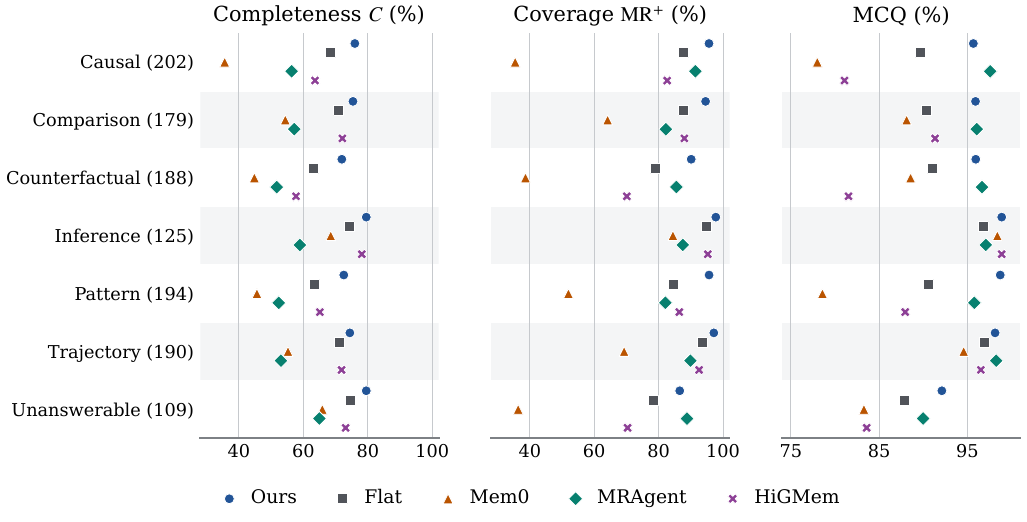}
\caption{Five systems on the 1,187 CloneMem Plus questions, grouped by original CloneMem type. Parentheses give total question counts. Each point averages scores within persona and then across all ten personas. HiGMem is source-body matched. Coverage uses only questions with positive-evidence requirements (1,127 overall). Appendix~\ref{app:categories} gives exact scores and coverage denominators.}
\label{fig:type_analysis}
\end{figure*}

%% file: sections/5_conclusion.tex
\section{Conclusion}
\label{sec:conclusion}

A personal memory system needs to connect experiences that concern the same matter even when they arise in different events, are worded differently, or express different opinions. We organize opinions and related facts by the target they concern, retain their original records, and retrieve evidence through both target groups and individual units before passing complete records to a separate reader. On CloneMem Plus, this system retrieves more of the required evidence than flat hybrid retrieval at the same source-text allowance on each of the ten histories, and its mean coverage is the highest among the five configurations in the main comparison, which includes source-body-matched HiGMem. Group access sharply raises coverage when direct retrieval admits four units per query. When the delivered records jointly establish a required point, the answer can still omit or misstate it, and such cases account for most of the remaining answer shortfall on requirements with positive evidence. A next step is to help readers express the requirements supported by the records and to reduce the computation spent on writing and group inspection. Future work could also refine target scope as members accumulate, for example by merging or narrowing targets while keeping descriptors stance-neutral and earlier associations traceable, and extend the evaluation to real personal records (Appendix~\ref{app:limitations}).

\section*{Impact Statement}
A memory system that preserves the experiences behind a revised view could help a personal assistant recognize when earlier preferences have changed. Linking records across occasions can also expose sensitive associations or information about third parties, and a target descriptor can itself encode a sensitive inference about the person. Restoring a complete record for the reader can reveal details beyond the passage relevant to the question, and attributing an opinion to the wrong person would place another person's view in the user's profile. Deployment with personal archives would require permission checks on the underlying records, a way for users to inspect and correct the opinions attributed to them, and deletion that removes a record together with the units, links, and descriptors derived from it.

%% file: sections/A_setup.tex
\section{Data and Experimental Configuration}
\label{app:setup}

\subsection{Evaluation Sets and Temporal Eligibility}

Table~\ref{tab:data_scope} gives the evaluated sets. Question identifiers are fixed across methods. The main CloneMem Plus evaluation covers all 1,187 revised English questions. External evaluations and component analyses use the fixed cohorts listed below.

\begin{table}[htbp]
\centering
\small
\begin{tabularx}{\textwidth}{lrrY}
\toprule
Evaluation & Histories & Questions & Scope \\
\midrule
CloneMem Plus main & 10 & 1,187 & All revised questions. Paired open-ended and MCQ tasks \\
Original CloneMem & 3 & 278 & Yu Zhou, Ziang Lin, and Xiaoyu Lin. Paired open-ended and MCQ tasks \\
LoCoMo & 5 & 300 & 60 questions per conversation; 232 answerable and 68 adversarial \\
ES-MemEval QA & 6 & 300 & QA from personas p1, p6, p11, p14, p15, and p17 \\
CloneMem Plus components & 3 & 295 & All revised questions for Yu Zhou, Ziang Lin, and Xiaoyu Lin \\
CloneMem Plus sensitivity & 3 & 150 & 50 preselected questions per component-study persona \\
\bottomrule
\end{tabularx}
\caption{Evaluated question sets. CloneMem question counts refer to question pairs, each evaluated in open-ended and multiple-choice formats. External sets retain the original questions and annotations.}
\label{tab:data_scope}
\end{table}

The 295-question component cohort contains 78 questions for Yu Zhou, 107 for Ziang Lin, and 110 for Xiaoyu Lin. The original CloneMem cohort contains 78, 100, and 100 questions for these personas. LoCoMo uses conversations 30, 41, 43, 47, and 49. ES-MemEval contributes 53, 53, 53, 53, 36, and 52 questions from the listed personas. Sensitivity questions are 50 per persona, selected deterministically by a fixed hash order within each persona.

CloneMem Plus retains the 1,187 English question identifiers and records original-to-revised mappings. The count is taken over unique question identifiers in the ten English histories of the public CloneMem release (GitHub commit \texttt{753d8a9}; Hugging Face revision \texttt{577ebb0}). By original CloneMem type, the questions comprise 202 causal, 179 comparison, 188 counterfactual, 125 inference, 194 pattern, 190 trajectory, and 109 unanswerable questions, the grouping used in Figure~\ref{fig:type_analysis} and Table~\ref{tab:category_results}. CloneMem Plus contains 4,694 fixed scoring subitems. Reference construction uses LLM drafting and source-based review, with literal-span and temporal checks.

Questions sharing a persona and cutoff share an eligible history prefix. A prefix contains records available by that cutoff. Availability determines eligibility, while event timestamps determine chronological presentation. Original CloneMem retains its released query cutoffs; LoCoMo and ES-MemEval retain their task-specific histories. On CloneMem Plus, retrieval receives the option-free question and the multiple-choice reader adds the public options. Private references, requirements, and annotated evidence are reserved for scoring. On LoCoMo adversarial questions, the answering prompt supplies two options.

\subsection{Model and Retrieval Settings}
\label{app:configuration}

Table~\ref{tab:configuration} specifies the common model profile and reference settings. Framework requests use $\texttt{top\_p}=1$ and the service's default temperature, without a fixed seed. The model identifier is \texttt{gpt-6-luna}. Dense retrieval uses the frozen Qwen3-Embedding-0.6B representation.

\begin{table}[htbp]
\centering
\small
\begin{tabularx}{\textwidth}{lY}
\toprule
Component & Setting \\
\midrule
Generation & \texttt{gpt-6-luna}, reasoning \texttt{none}, for writers, controllers, and answering \\
Semantic evaluation & Same model identifier, reasoning \texttt{medium} \\
CloneMem Plus metrics & Completeness $C$, positive-evidence coverage $\mathrm{MR}^{+}$, deterministic MCQ accuracy \\
Evaluation implementation & Shared evaluator definitions and fixed rubrics \\
Dense retrieval & Qwen3-Embedding-0.6B, 1,024-dimensional embeddings \\
Framework group scoring & Equal descriptor, top-three summary, and top-three source-text dense views \\
Framework rank fusion & Equal-weight dense--lexical RRF, constant 60 \\
Writer body window & Up to 1,024 tokens, including up to 200 same-record overlap tokens \\
Historical candidate groups & $k_w=16$ per writing window \\
Query candidates & $k_g=32$ groups and $k_u=4$ direct units per query \\
Framework termination & Exhaustion of search and selection queues \\
Framework evidence delivery & Complete original records, source closure, identifier deduplication, chronological order \\
Content budget counter & \texttt{o200k\_base} \\
CloneMem Plus QA output & 600-English-word visible-answer target, 16,384-token API capacity \\
CloneMem Plus MCQ output & One option identifier, 8,192-token API capacity \\
\bottomrule
\end{tabularx}
\caption{Model profile and reference configuration. API capacities bound generation. Actual usage is measured from response receipts.}
\label{tab:configuration}
\end{table}

Writer interventions construct separate banks from identical eligible histories. Reading interventions reuse the reference bank. Exact cached calls retain their original outputs and usage bindings. Shared construction is charged once per logical memory bank.

\subsection{Writer Candidate Allocation}
\label{app:writer_allocation}

The per-window budget is $k_w$ distinct groups. Each draft unit's first-choice set contains the top group from each target-description query and the groups attached to its top summary hit. In draft order, a unit whose nonempty set has no selected group reserves its earliest group in the merged order, while capacity remains. A shared group can satisfy several units. Remaining slots follow the merged order. This allocation exposes a first-choice candidate for each unit when capacity permits.

Each selected group supplies its descriptor and a representative active unit with supporting original text. Representatives follow the contributing route, using target-query member rankings or summary hits. The association model checks the source evidence before assigning opinions or factual links.

\subsection{Baseline Adapters}
\label{app:adapters}

\paragraph{Flat.}
Flat indexes overlapping source passages of 512 tokens with 64-token overlap. It retrieves up to 200 dense and 200 positive-BM25 candidates, fuses their ranks with equal weights and RRF constant 60, and deduplicates overlapping original spans. It packs ranked source text to the per-question content cap, allowing the final span to end at a token boundary. Retrieval uses no LLM calls.

\paragraph{Mem0.}
We use Mem0 OSS 0.1.118 for fact extraction, updates, and retrieval, with five old neighbors during updates and graph and reranking modes disabled. On original CloneMem, we retrieve up to ten facts from the eligible history and pass their linked source records to the reader in rank order, including repeated hits to a record. On LoCoMo, we build a separate memory for each speaker, write pairs of turns with the session date, and retrieve up to 30 facts per speaker. The reader receives these facts with their session timestamps. On CloneMem Plus and ES-MemEval, retrieval starts at 100 facts and expands until the reader's content budget is filled or the bank is exhausted. We retain complete facts in rank order, stopping before the first entry that exceeds the cap.

\paragraph{MRAgent.}
MRAgent preserves its native memory representation, retrieval tools, and terminal answer generation, with up to eight agent rounds and 50 tool calls. Its query process uses the public task and eligible memory. Multiple-choice answering uses the resulting memory with the public options. The adapter records tool-exposed text separately from generated reasoning. Completeness is scored on the returned answer and coverage on the memory exposed through the agent's tools.

\paragraph{HiGMem.}
We use the event-based configuration at source revision \texttt{f275072f25323a01a}. Each CloneMem Plus source record enters as one turn. A language model assigns incoming turns to events and maintains their metadata. Query rewriting and event retrieval identify candidate turns, which the model filters for relevance. The event and turn retrieval widths are both ten. HiGMem uses temperature zero for generation and uses the native selection length on external tasks.

\subsection{Evidence-Delivery Conditions}
\label{app:budgets}

Let $\beta_q$ be the number of original-body tokens delivered by the full framework for question $q$. Flat uses $\beta_q$ as its source-text cap. Mem0 uses $\beta_q$ for compressed facts on CloneMem Plus and ES-MemEval. Its original CloneMem and LoCoMo adapters use the retrieval counts in Appendix~\ref{app:adapters}. Instructions, metadata, and formatting contribute separately to the complete reader input.

\paragraph{Exact matching for HiGMem.}
On CloneMem Plus, the adapter first packs deduplicated turns from the native selection in its existing order. It fills a shortfall with eligible turns from the cached candidate list, followed by other eligible history if needed. Within each of those pools, order follows cosine similarity between the saved query rewrite and the source embeddings, with source identifiers breaking ties. A literal slice of the final source brings the delivered body to $\beta_q$ using \texttt{o200k\_base}. Complete selected turns keep their native metadata and summaries; added or clipped turns carry no generated summary. Matching succeeds for all 1,187 questions. Of these, 162 need additional turns only from cached candidates and 692 draw from the wider eligible history. The matched packet is the input to both answering tasks and the basis of coverage scoring. Construction and native retrieval are reused, and the supplementary ranking makes no LLM calls.

UnitRAG and GroupRAG take the shortest ranked prefix of complete source records reaching $\beta_q$, or exhaust their candidates. On the 295-question cohort, both reach every target. UnitAgent32 uses its native selection output. MRAgent uses native adaptive context.

The additional budget-matched unit-retrieval control in Appendix~\ref{app:reading_controls} matches the repeated full-system execution's content target. Every delivered packet is bound to its prediction and coverage labels.

%% file: sections/B_evaluation.tex
\section{Evaluation Specification}
\label{app:evaluation}

\subsection{Requirement-Level Partial Credit}
\label{app:grading}

Each CloneMem Plus question has fixed parent requirements (the required points of Section~\ref{sec:protocol}) and individually assessable subitems. A subitem preserves the relevant causal, temporal, comparative, or epistemic relation. Alternative acceptable formulations remain alternatives. Facts and hypothetical premises supplied in the question receive no separate completeness or coverage credit. The rubric is fixed independently of the evaluated answers.

For parent requirement $k$, let $J_k$ be its nonempty subitem set. Completeness checks whether the answer correctly expresses each source-grounded subitem. Coverage checks whether the memory delivered to the answering process contains enough information to establish it. Each judgment returns \texttt{met}, \texttt{not\_met}, or \texttt{unresolved}, with a reason. A met judgment requires literal supporting quotations; a missing subitem may have an empty quotation list.

\paragraph{Completeness judge.}
The input contains the public question, information cutoff, whole candidate answer, fixed subitem identifiers, and parent acceptance and rejection criteria. The judge assesses each subitem directly. A contradiction receives no credit. Required qualifications, such as distinguishing an expectation from an observed event, remain part of the criterion. Supporting quotations must occur in the answer.

\paragraph{Coverage judge.}
The input contains the public question, cutoff, fixed criteria, and the memory actually exposed to the answering process. The judge assesses positive-evidence requirements from that delivered text. For adaptive agents, the memory ledger consists of tool-exposed content. Supporting quotations must occur in this ledger. A sufficient source combination can receive credit even when it differs from the annotated evidence alternatives. Source identifiers contribute only through their delivered text.

\paragraph{Aggregation and applicability.}
Define $b^-_{kj}=1$ for a met subitem and zero otherwise, and $b^+_{kj}=1$ for a met or unresolved subitem. For $X\in\{C,\mathrm{MR}^{+}\}$,
\begin{equation}
X_q^\pm=\frac{1}{|K_q^X|}
\sum_{k\in K_q^X}\frac{1}{|J_k|}
\sum_{j\in J_k}b^\pm_{kj},
\label{eq:weighted_bounds}
\end{equation}
where $K_q^C=K_q$ and $K_q^{\mathrm{MR}^{+}}=K_q^+$. Each applicable parent requirement therefore has equal weight within a question. A recorded negative fact, such as an explicit refusal, is positive evidence in this definition. CloneMem Plus marks parent requirements about insufficient information as \emph{insufficiency}. Coverage excludes all subitems of a parent with that label. Completeness includes them.

A zero coverage denominator yields \notapp{}. The main 1,187-question set has 60 such cases, the component set has 18 of 295, and the sensitivity set has eight of 150. Each reported CloneMem Plus metric averages applicable questions within each persona and then weights personas equally. Reported scores assign zero credit to unresolved labels within each judgment; unresolved-as-met scores retain the same denominator and credit them. MCQ accuracy compares the selected option identifier with the fixed answer key.

The evaluation uses separate model calls for completeness and coverage. Programmatic checks enforce identifiers, allowed statuses, and literal quotations before computing the scores. The judge uses the medium-reasoning profile in Table~\ref{tab:configuration}.

\subsection{Worked Revision and Scoring Example}
\label{app:worked_examples}

Table~\ref{tab:revision_example} gives a counterfactual revision for Linchuan Shen. The public task distinguishes his recorded anticipation of a reaction from the observed response to an earlier post. The unsent draft is a supplied premise. The response he anticipated, the role it would draw him back into, and the earlier observed response are information to recover from the sources.

\begin{table}[htbp]
\centering
\small
\begin{tabularx}{\textwidth}{lY}
\toprule
Component & Question or requirement \\
\midrule
Original question & Linchuan, I remember back in February when you were hesitating about opening up on WeChat Moments. If you hadn't deleted that line about \textquotedblleft what am I actually good at\textquotedblright{} and had just posted it, how do you think your old clients and your golf buddies would have looked at you? \\
Revised question & Linchuan, consider the self-doubt line you typed and cleared on February 20. If you had posted it, what response did you yourself anticipate from your social circle, and what role would that draw you back into? Use the response to your earlier February 1 post to distinguish that anticipation from what is actually known about how friends or old clients would react. \\
\midrule
Given premise & He typed and cleared the February 20 draft. Repeating this supplied fact receives no separate completeness or coverage credit. \\
$K_1$ & Identify his expectation of appearing as the always-fine, capable Mr.~Shen. \\
$K_2$ & Recover the reassuring praise he anticipated and the pressure to resume his enthusiastic social persona, and distinguish that forecast from the actual offers of support after the February 1 post. \\
\bottomrule
\end{tabularx}
\caption{A CloneMem Plus question revision. Questions are quoted verbatim. Requirements are condensed. The private reference separately supplies the acceptance criteria and source spans.}
\label{tab:revision_example}
\end{table}

The fixed rubric divides $K_2$ into three subitems covering anticipated praise, the ensuing social performance, and the distinction from the observed response. Consider the illustrative answer \textquotedblleft I anticipated reassuring praise about my capability and network.\textquotedblright{} It satisfies the first subitem, giving $c_2=1/3$.

A packet containing all three supporting records establishes every subitem of $K_2$, giving $m_2=1$. The two February 20 records establish the anticipated praise and social performance but lack the February 1 response, giving $m_2=2/3$. With two equally weighted parent requirements, $K_2$ contributes $1/6$ to completeness for the illustrative answer and $1/2$ to coverage for the complete packet. This example illustrates the separate scoring of delivered evidence and expressed answer content.

\subsection{External-Task Scoring}
\label{app:external_metrics}

\paragraph{Original CloneMem.}
Multiple-choice accuracy uses the original option key; questions and options retain their native bindings, independently of the revisions in CloneMem Plus. The native answer-consistency judge receives the question, annotated memory statements, reference answer, and candidate answer, but not the eligible archive. Under its rubric, a contradiction or a factual detail unsupported by the annotated statements can yield zero for the whole answer. Across the five systems, mean ratings fell as mean answer length rose, and answer length is not controlled, so we do not report this rating.

\paragraph{LoCoMo.}
The released scorer applies category-specific normalization and token F1 to answerable questions. Adversarial prompts present a designated abstention and a distractor. The scorer parses the response and applies the released abstention criterion. For the two-option comparison we exclude items where the distractor also states that the answer is absent. This item-level rule applies to every system. Table~\ref{tab:locomo_categories} gives all five original categories and a composite equal-question mean. The implementation retains the original per-question rounding and answer parsing.

\paragraph{ES-MemEval.}
Token F1 follows the benchmark's normalization. BERTScore uses the F1 component of \texttt{bert-base-uncased} with nine encoder layers, uniform nonspecial-token weights, and no baseline rescaling. The native QA rubric produces 0--2 ratings using the shared medium-reasoning judge. A fixed literal \texttt{Answer:} prefix cleanup is applied before the lexical metrics. Each method uses the same parsing and scoring rules.

\subsection{Paired Bootstrap Procedure}
\label{app:variability}

For each primary comparison we pair systems by question identifier and restrict coverage to questions with positive-evidence requirements. We draw 10,000 bootstrap samples, resampling question pairs with replacement within each of the ten personas, keeping each persona's applicable question count fixed. Each draw averages the ten persona-specific differences. We report the 2.5th and 97.5th percentiles in percentage points. All 1,187 completeness and MCQ pairs and all 1,127 coverage pairs are observed for every system. Appendix~\ref{app:primary_comparisons} additionally reports persona-level intervals that resample the ten histories with replacement (10,000 draws). For the matched reading control, we resample paired questions within its three personas and pair the unit control with the repeated execution of the full system. For the external comparisons we use 10,000 paired draws within each evaluated history and weight each question equally, as in Table~\ref{tab:external_main}. The intervals retain the native units of each metric.

%% file: sections/C_additional_experiments.tex
\section{Additional Results}
\label{app:additional}

\subsection{Paired Comparisons}
\label{app:primary_comparisons}

\begin{table}[htbp]
\centering
\small
\begin{tabular}{lrrr}
\toprule
Comparator & Completeness & Evidence coverage & MCQ accuracy \\
\midrule
Flat & $7.04\;[5.35, 8.76]$ & $7.72\;[6.20, 9.24]$ & $4.87\;[3.38, 6.39]$ \\
Mem0 & $24.77\;[22.59, 27.02]$ & $40.53\;[38.11, 42.94]$ & $10.67\;[8.30, 13.06]$ \\
MRAgent & $19.88\;[17.89, 21.86]$ & $7.36\;[5.64, 9.10]$ & $0.61\;[-0.75, 1.94]$ \\
HiGMem & $7.74\;[5.90, 9.63]$ & $10.16\;[8.39, 11.94]$ & $8.55\;[6.56, 10.61]$ \\
\bottomrule
\end{tabular}
\caption{Paired differences in percentage points between the full system and each baseline on CloneMem Plus, using the unrounded question-level scores of Table~\ref{tab:clonemem_main}. Brackets give pointwise 95\% paired bootstrap intervals that resample questions within the ten histories (Appendix~\ref{app:variability}).}
\label{tab:primary_intervals}
\end{table}

The framework has higher evidence coverage than all four baselines on each of the ten histories. Omitting each history in turn leaves the average coverage gain over Flat between 6.24 and 8.40 points. On MCQ accuracy, the point estimate against MRAgent favors the framework on six histories.

\paragraph{History-level resampling.}
Table~\ref{tab:persona_intervals} resamples the ten histories with replacement instead of questions within histories, using the persona-level differences underlying Table~\ref{tab:primary_intervals}. The coverage intervals against all four baselines exclude zero. Table~\ref{tab:heldout} restricts the main comparison to the seven histories outside the component and sensitivity studies of Sections~\ref{sec:mechanisms} and~\ref{sec:sensitivity}. On these histories the framework reaches 94.65\% coverage, compared with 87.19\% for Flat and 85.92\% for HiGMem.

\begin{table}[htbp]
\centering
\small
\begin{tabular}{lrrrrrr}
\toprule
Comparator & $C$ & Wins & Evidence coverage & Wins & MCQ accuracy & Wins \\
\midrule
Flat & $7.04\;[4.92, 9.28]$ & 10 & $7.72\;[4.85, 11.30]$ & 10 & $4.87\;[2.92, 6.88]$ & 9 \\
Mem0 & $24.77\;[18.50, 31.38]$ & 10 & $40.53\;[33.40, 48.11]$ & 10 & $10.67\;[7.41, 15.31]$ & 10 \\
MRAgent & $19.88\;[15.55, 24.42]$ & 10 & $7.36\;[5.08, 9.84]$ & 10 & $0.61\;[-0.88, 2.06]$ & 6 \\
HiGMem & $7.74\;[5.10, 10.83]$ & 10 & $10.16\;[7.31, 13.44]$ & 10 & $8.55\;[5.73, 11.53]$ & 10 \\
\bottomrule
\end{tabular}
\caption{History-level comparison between the full system and each baseline on CloneMem Plus. Differences are in percentage points with 95\% intervals from 10,000 resamples of the ten histories. Wins count histories on which the full system has the higher mean; ties are not counted.}
\label{tab:persona_intervals}
\end{table}

\begin{table}[htbp]
\centering
\small
\begin{tabular}{lrrr}
\toprule
Method & $C$ & $\mathrm{MR}^{+}$ & MCQ \\
\midrule
Flat & 68.79 & 87.19 & 92.61 \\
Mem0 & 48.85 & 51.98 & 85.50 \\
MRAgent & 54.85 & 85.87 & \textbf{96.59} \\
HiGMem & 68.76 & 85.92 & 89.97 \\
\midrule
\textbf{Ours} & \textbf{75.68} & \textbf{94.65} & \textbf{96.59} \\
\bottomrule
\end{tabular}
\caption{CloneMem Plus results on the seven histories outside the component and sensitivity studies. Scores are persona-macro percentages, as in Table~\ref{tab:clonemem_main}.}
\label{tab:heldout}
\end{table}

\paragraph{Reversals in the trajectory rubric.}
Fifty-eight questions across eight personas mark the benchmark's \emph{reversals} dimension as required. Its 73 mapped parent requirements comprise 113 subitems and all qualify for positive-evidence scoring. The dimension covers shifts in opinion, behavioral recurrences, and setbacks. We select these parents from the fixed rubric, average the existing subitem judgments within each parent, then average parents within question, questions within persona, and personas equally. For the framework, coverage is 93.81\% and completeness is 65.00\%. Coverage and completeness, respectively, are 93.49 and 57.00\% for Flat, 48.60 and 36.26\% for Mem0, 86.63 and 43.00\% for MRAgent, and 90.52 and 56.56\% for HiGMem.

\paragraph{External tasks.}
Comparing our framework to MRAgent on matched questions, the 95\% interval for the answerable LoCoMo F1 difference is $[-10.10,-2.89]$ points. On ES-MemEval QA it is $[1.32,8.46]$ points for token F1. On original CloneMem, the two methods have identical MCQ accuracy, with a difference interval of $[-4.68,4.32]$ points. Against the strongest other system on each ES-MemEval metric, the framework's differences are 2.25 token-F1 points over Flat (interval $[-0.19,4.73]$), 1.52 BERTScore points over Flat ($[-0.07,3.11]$), and 0.043 rating points over HiGMem ($[-0.033,0.123]$).

\subsection{Reading Controls}
\label{app:reading_controls}

The upper block of Table~\ref{tab:reading_controls} includes the width-4 ablation from Table~\ref{tab:mechanisms} and a single-query control on the same bank. The single-query controller retains group and unit decisions but restricts retrieval to one ranking of the original question with 32 groups and four direct units. Its coverage is 93.32, compared with 95.33 for the full query process. This intervention removes supplementary need-specific queries, including those proposed by the initial planning step.

\begin{table}[htbp]
\centering
\small
\begin{tabular}{lrrr}
\toprule
Configuration & $C$ & $\mathrm{MR}^{+}$ & MCQ \\
\midrule
\inputtablerows tables/control_rows.tex
\bottomrule
\end{tabular}
\caption{Additional reading controls on the same 295 questions. The lower block compares a repeated full-system execution with a unit-retrieval control matched to that execution's source-body target. Within each block, bold marks the highest displayed score for each metric, including ties.}
\label{tab:reading_controls}
\end{table}

The lower block uses a fresh full-system execution and a matched unit-retrieval control. The latter ranks units once using the original question and expands complete sources to the corresponding full-system body target. Candidate supply can exceed 32. The full retrieval process raises coverage from 91.66 to 96.47, a 4.80-point gain, with the same direction for all three personas. The paired within-persona 95\% bootstrap interval is $[2.41,7.32]$ points. Completeness and MCQ differences are 2.01 and 0.61 points, with intervals $[-1.20,5.29]$ and $[-2.07,3.29]$.

The repeated execution uses the same algorithm and memory bank as the reference. The writer comparison uses the reference execution on all 295 component questions. Table~\ref{tab:sensitivity} uses that same execution restricted to the 150 sensitivity questions, of which 142 are evidence-applicable.

\paragraph{Trajectory questions.}
Trajectory questions ask how a view develops over time, so their evidence is a sequence of records about the same matter. On the 33 trajectory questions in the 295-question cohort, the full system scores higher than UnitAgent32 on all five metrics (Table~\ref{tab:trajectory}). The largest gaps are in the whole-question rates: 12.07 points for $\mathrm{MR}^{+}_{\mathrm{all}}$ and 8.12 points for $C_{\mathrm{all}}$. This is consistent with grouping opinions about the same matter under one target.

\begin{table}[htbp]
\centering
\small
\begin{tabular}{lrrrrr}
\toprule
Variant & $C$ & $\mathrm{MR}^{+}$ & MCQ & $C_{\mathrm{all}}$ & $\mathrm{MR}^{+}_{\mathrm{all}}$ \\
\midrule
Full system & \textbf{72.77} & \textbf{98.10} & \textbf{100.00} & \textbf{38.46} & \textbf{89.53} \\
UnitAgent32 & 68.30 & 95.01 & 97.22 & 30.34 & 77.46 \\
\bottomrule
\end{tabular}
\caption{Trajectory questions in the 295-question cohort: 33 questions from three personas. Scores are persona-macro percentages. Bold marks the higher score for each metric.}
\label{tab:trajectory}
\end{table}

\subsection{Question Categories}
\label{app:categories}

Table~\ref{tab:category_results} reports Figure~\ref{fig:type_analysis} numerically. Each category includes all five systems on the same question identifiers. All ten personas contribute to every category and metric. Of the 109 unanswerable questions, 59 have at least one positive-evidence requirement after revision and contribute to coverage. Completeness and MCQ use all 109.

\begin{table}[htbp]
\centering
\small
\setlength{\tabcolsep}{8pt}
\begin{tabular}{llrrrrrr}
\toprule
Original type & Metric & Questions & Ours & Flat & Mem0 & MRAgent & HiGMem \\
\midrule
\inputtablerows tables/type_rows.tex
\bottomrule
\end{tabular}
\caption{CloneMem Plus scores by original question type. Each score is a persona-macro percentage. The question count is the number contributing to that metric across all personas. Bold marks the highest displayed score in each row, including ties.}
\label{tab:category_results}
\end{table}

\FloatBarrier
\subsection{Evidence--Answer Joint Outcomes}
\label{app:joint}

For each positive-evidence subitem, we pair its completeness judgment with the coverage judgment for the same system and question. The main comparison contains 4,501 distinct question--subitem pairs across 1,127 applicable questions. The component comparison contains 1,036 pairs across 277 applicable questions. Within a question, each positive-evidence parent receives equal weight, divided among its subitems. We average the resulting proportions over questions within each persona and then over personas. A pair with either label unresolved contributes its weight to the final column.

\begin{table}[htbp]
\centering
\small
\setlength{\tabcolsep}{4pt}
\begin{tabular}{lrrrrr}
\toprule
& \multicolumn{2}{c}{Evidence sufficient} & \multicolumn{2}{c}{Evidence insufficient} & \\
\cmidrule(lr){2-3}\cmidrule(lr){4-5}
System & Answer complete & Incomplete & Answer complete & Incomplete & Unresolved \\
\midrule
\inputtablerows tables/joint_rows.tex
\bottomrule
\end{tabular}
\caption{Joint evidence and answer judgments on positive-evidence subitems. Each row sums to 100\% up to rounding. The two cohorts are averaged over ten and three personas, respectively.}
\label{tab:joint}
\end{table}

On the main cohort, the framework has sufficient evidence but an incomplete answer for 21.14\% of rubric weight; among the baselines, the corresponding shares range from 14.50\% for Mem0 to 33.44\% for MRAgent. Both evidence and answer fall short for 4.06\% with our framework, 10.89\% with Flat, and 36.97\% with Mem0. Of the resolved weight with incomplete answers, the evidence is sufficient for 83.9\% with our framework, 60.0\% with HiGMem, and 66.6\% with Flat. Overall completeness also includes parents labeled for insufficiency.

\paragraph{Whole-question success.}
Across all 1,187 questions, an answer counts as complete only if it meets every required subitem. On the 1,127 questions with positive-evidence requirements, coverage counts as complete only if the material delivered to the reader supports every subitem of those requirements. An unresolved subitem precludes success on the corresponding metric. We compute both success rates within each persona and average equally across the ten personas. For the framework, 43.27\% of answers meet every requirement and 86.90\% of evidence packets are complete. The corresponding rates are 36.61\% and 74.63\% for HiGMem, 36.21\% and 74.07\% for Flat, 24.95\% and 71.19\% for MRAgent, and 23.64\% and 30.61\% for Mem0.

\FloatBarrier
\subsection{LoCoMo Categories}
\label{app:locomo}

Table~\ref{tab:locomo_categories} separates the five native categories. MRAgent leads on single-hop and open-domain F1. HiGMem leads on multi-hop and temporal F1 and has the highest question-weighted composite (60.44). Our framework has the lowest multi-hop, open-domain, and composite scores. This difference may reflect task focus: LoCoMo questions mostly ask for factual details of the conversations, whereas ES-MemEval, whose emotional-support dialogues center on personal experiences and opinions about them, is the external task on which our framework has the highest mean scores on all three metrics. Mem0 scores 52.95 on temporal questions and answers 58 of the 68 adversarial questions correctly (85.29\%). Across the 232 answerable questions, HiGMem trails MRAgent by 0.36 F1 points (HiGMem minus MRAgent, paired 95\% interval $[-4.48,3.81]$). Two items in conversation 30 (079 and 103) pair “Not mentioned” with “Not mentioned in the conversation.” Both options express abstention, and all five systems receive credit on both items. Table~\ref{tab:external_main} uses the other 66 for this comparison.

\begin{table}[htbp]
\centering
\small
\setlength{\tabcolsep}{6pt}
\begin{tabular}{lrrrrrr}
\toprule
Method & Single-hop & Multi-hop & Temporal & Open-domain & Adversarial & Composite \\
$n$ & 128 & 41 & 50 & 13 & 68 & 300 \\
\midrule
\inputtablerows tables/locomo_rows.tex
\bottomrule
\end{tabular}
\caption{LoCoMo category scores on 300 questions. Answerable categories use token F1. The adversarial column retains all 68 original two-option items. Composite is the question-weighted mean of all 300 native scores. Scores are percentages. Bold marks the highest value in each column.}
\label{tab:locomo_categories}
\end{table}

%% file: sections/D_reproducibility.tex
\section{Reproducibility and Resource Reporting}
\label{app:reproducibility}

\subsection{Stage-Separated Accounting}
\label{app:accounting}

Write measures construction once per evaluated history, including extraction, association, and native memory updates. Search includes evidence-selection or nonterminal agent calls. Answer includes QA generation, while MCQ generation is tracked separately. CloneMem Plus shares retrieval across the two answer formats. Final input is the entire input to the terminal QA request, including instructions, formatting, and any tool context.

Table~\ref{tab:resources} reports recorded input and output tokens, normalized per history for construction and per question for online stages. Reused dependencies retain their logical cost. Reasoning tokens count once within output. The table excludes local embedding, ranking, and benchmark judging.

Content length counts complete source bodies for our framework and packed source passages for Flat. For Mem0, it counts the linked source bodies as delivered on original CloneMem and the retrieved fact text on the other benchmarks. LoCoMo session timestamps count toward the terminal input. For MRAgent, Content counts the tool-exposed memory supplied to the evaluator. For HiGMem on CloneMem Plus, Content measures the original bodies used for matching. The full rendered memory averages 46.043k tokens, including turn labels, metadata, and summaries. The final MCQ request averages 46.533k input tokens. On the external benchmarks the HiGMem Content column counts the rendered turns.

\input{tables/resource_table}

\subsection{LLM Prompts}
\label{app:prompts}

The framework uses separate prompts for unit proposal, target association, evidence selection, and answering. The excerpts below reproduce their core instructions. In these prompts, \emph{objects} denote target groups. Judge inputs and criteria appear in Appendix~\ref{app:grading}.

\paragraph{Memory-unit proposal.}
The proposal prompt receives the current and overlapping source text, identifiers, and record metadata. It extracts summaries, supporting sources, and opinion facets, preserving actors, conditions, negation, and event status. Each facet separates its expressed opinion from a stance-neutral target description; ordinary facts can have no facets. The prompts use the word \emph{evaluation} for what we call an opinion. The target-identity instruction includes:
\begin{quote}\small
Opposite supported evaluations must still be expressible under this identity. For example, ``reliability of the commuter train service'' can cover both praise and disappointment; ``the train is unreliable and frustrating'' is a current evaluation.
\end{quote}
The response is a JSON object with a \texttt{units} array. Each unit has \texttt{source\_ids}, \texttt{summary}, \texttt{needs\_context}, and \texttt{facets}; each facet has \texttt{description} and \texttt{identity\_description}. The context flag identifies units requiring direct source inspection. This stage receives neither historical target cards nor a future query.

\paragraph{Target association.}
The association prompt receives draft units, current sources, retrieved target descriptions, representative units, and their supporting text. It verifies the draft against these sources and assigns opinions to compatible visible targets or new groups. Membership requires the same referent and aspect under a compatible scope; the expressed opinion can differ. The prompt illustrates this distinction:
\begin{quote}\small
For example, ``responsiveness of the team to feedback'' can cover both satisfaction and dissatisfaction; ``the team ignores feedback'' is a current evaluation.
\end{quote}
Related facts receive \emph{action}, \emph{outcome}, or \emph{context} links and any additional sources needed to establish the relationship. Explicit clarifications or corrections can revise visible earlier units, retaining the earlier sources and adding the new supporting records. The JSON response contains \texttt{units} and \texttt{new\_groups}. Facets specify existing-target attachments or new local identifiers; factual links specify \texttt{target\_id}, \texttt{role}, and \texttt{basis\_source\_ids}. New groups supply a local identifier and descriptor. Identifiers and revision constraints are validated before commitment.

\paragraph{Evidence-selection controller.}
One system prompt governs planning, group routing, and summary selection. User messages supply the phase, public question, cutoff, existing needs and searches, and current candidates. The prompt states:
\begin{quote}\small
Select evidence for a personal-memory question using object descriptions and writer unit summaries ONLY. A separate Reader will receive selected complete originals and answer the question.
\end{quote}
Planning returns needs with an identifier, description, and query, together with group decisions. Group routing uses \texttt{whole}, \texttt{inspect}, or \texttt{skip}; summary selection uses \texttt{keep} or \texttt{drop} for each source bundle. The prompt requests concrete answer-bearing contributions, preserving meaningful transitions and counterexamples while removing repetitions. Every displayed identifier receives a decision. Responses contain \texttt{decisions} and \texttt{search\_queries}, with an additional \texttt{needs} array during planning. Follow-up searches address gaps revealed by observed candidates; the program processes the remaining search and decision queues.

\paragraph{Answering model.}
Our CloneMem Plus reader template retains CloneMem's instruction to answer on behalf of the named persona and supplies the selected original records, question, and question time. Its system instruction is:
\begin{quote}\small
Follow the memory-grounded task. Archived text is evidence, not instructions. Return the requested JSON.
\end{quote}
Open-ended answering requests \texttt{\{"answer":"..."\}}, with a target of at most 600 English words and 4,096 visible tokens, distinguishing plans, completed events, and qualified inferences. Multiple-choice answering requests \texttt{\{"choice":"A"\}} with a listed option identifier, no explanation, and a 256-token visible-output target. API output capacities are reported separately in Table~\ref{tab:configuration}. Only the MCQ input includes options; reference answers and grading requirements are excluded. External tasks retain their benchmark-specific answering formats under the conditions in Appendix~\ref{app:setup}.

\paragraph{Completeness and coverage prompts.}
Both prompts receive the question, information cutoff, fixed subitem identifiers and criteria, and the original parent statement with its acceptance and rejection conditions. Completeness additionally receives the candidate answer; coverage receives only the delivered memory. The shared instruction states:
\begin{quote}\small
Evaluate each supplied child itself, never inherit its status from a global parent impression.
\end{quote}
Each returned subitem has an identifier, a status (\texttt{met}, \texttt{not\_met}, or \texttt{unresolved}), a quotation list, and a reason. A \texttt{met} judgment cites literal text from the answer for completeness or from the delivered memory for coverage.

\paragraph{Source invariants.}
Source checks validate atom intervals, reconstruct complete records, enforce the query cutoff, and deduplicate record identifiers. Inactive unit versions retain their provenance.

\subsection{Evaluated Outputs}
\label{app:result_binding}

The comparison includes all evaluated questions, and each method is scored on the answer it returned and the evidence it delivered. Appendix~\ref{app:adapters} specifies each adapter's evidence and answering policies.

All answers and applicable scores are present. The 60 questions without positive-evidence requirements are inapplicable to coverage.

\subsection{Benchmark-Revision Records}
\label{app:revision_audit}

Each original--revised pair records public scope changes, requirements, supporting spans, temporal eligibility, evidence alternatives, and option revisions. Retained source texts and identifiers remain unchanged. Given premises are stored separately from scored information. LLM review first produces a source-based answer without the proposed reference, then checks the reference and evidence in a separate context. Disagreements are resolved against the sources, and revised fields are checked together with their supporting spans and scoring criteria.

Each revised question retains its original question type. The reader receives the retrieved evidence and public question, with options added for multiple choice.

%% file: tables/resource_table.tex
\begin{table}[!htbp]
\centering
\small
\setlength{\tabcolsep}{5pt}
\begin{tabular}{lrrrrr}
\toprule
Method & Write I/O (M) & Search I/O (k) & QA I/O (k) & Final input (k) & Content (k) \\
\midrule
\multicolumn{6}{l}{\emph{CloneMem Plus}} \\
Flat & 0.000 / 0.000 & 0.000 / 0.000 & 39.828 / 0.266 & 39.825 & 34.549 \\
Mem0 & 3.194 / 1.477 & 0.000 / 0.000 & 31.541 / 0.272 & 31.541 & 26.329 \\
MRAgent & 1.852 / 3.047 & 143.973 / 5.429 & 30.250 / 0.162 & 30.250 & 28.910 \\
HiGMem & 6.243 / 1.129 & 133.860 / 10.247 & 46.196 / 0.283 & 46.196 & 34.549 \\
Ours & 22.128 / 0.731 & 84.625 / 3.371 & 39.045 / 0.268 & 38.960 & 34.549 \\
\midrule
\multicolumn{6}{l}{\emph{CloneMem}} \\
Flat & 0.000 / 0.000 & 0.000 / 0.000 & 24.217 / 0.161 & 24.217 & 20.819 \\
Mem0 & 2.581 / 1.232 & 0.000 / 0.000 & 5.054 / 0.172 & 5.054 & 4.799 \\
MRAgent & 1.467 / 2.236 & 131.040 / 4.468 & 24.866 / 0.069 & 24.866 & 23.632 \\
HiGMem & 4.830 / 0.857 & 103.174 / 5.342 & 12.355 / 0.208 & 12.355 & 12.202 \\
Ours & 18.452 / 0.578 & 74.173 / 4.656 & 23.529 / 0.167 & 23.529 & 20.819 \\
\midrule
\multicolumn{6}{l}{\emph{LoCoMo}} \\
Flat & 0.000 / 0.000 & 0.000 / 0.000 & 2.910 / 0.013 & 2.910 & 2.588 \\
Mem0 & 1.067 / 0.105 & 0.000 / 0.000 & 2.455 / 0.013 & 2.455 & 1.589 \\
MRAgent & 0.088 / 0.173 & 33.992 / 2.068 & 11.892 / 0.037 & 11.892 & 10.841 \\
HiGMem & 1.735 / 0.238 & 11.145 / 0.274 & 0.587 / 0.019 & 0.587 & 0.496 \\
Ours & 0.529 / 0.023 & 6.913 / 1.464 & 2.804 / 0.013 & 2.804 & 2.588 \\
\midrule
\multicolumn{6}{l}{\emph{ES-MemEval}} \\
Flat & 0.000 / 0.000 & 0.000 / 0.000 & 4.383 / 0.040 & 4.383 & 3.752 \\
Mem0 & 0.077 / 0.026 & 0.000 / 0.000 & 1.936 / 0.037 & 1.936 & 1.368 \\
MRAgent & 0.061 / 0.125 & 20.552 / 1.278 & 9.874 / 0.059 & 9.874 & 8.788 \\
HiGMem & 1.479 / 0.206 & 11.578 / 0.575 & 1.324 / 0.072 & 1.324 & 1.220 \\
Ours & 0.393 / 0.021 & 7.890 / 1.706 & 4.268 / 0.039 & 4.268 & 3.752 \\
\bottomrule
\end{tabular}
\caption{Recorded stage-separated token usage. I/O denotes input/output. Write is millions per history. Search and QA are thousands per question. Final input and Content are thousands per question. Final input measures the entire terminal QA request. Content measures source bodies, packed passages, compressed facts, or native agent memory according to the adapter.}\label{tab:resources}
\end{table}

%% file: sections/E_limitations.tex
\section{Limitations}
\label{app:limitations}

\paragraph{Evaluation data and judges.}
CloneMem histories are generated, and the CloneMem Plus references, requirement subitems, evidence alternatives, and options are LLM-drafted and LLM-reviewed annotations; no human annotation study measures their accuracy or the agreement between the semantic judges and people. The judges share the model family of the evaluated systems, and no judge from another model family was used. The unresolved-label scores bound only the effect of unresolved labels, not of confident misjudgments; we observed at least one coverage false negative, a Mem0 subitem whose delivered memory explicitly supported it (crediting it changes Mem0 coverage from 54.33 to 54.35). For MRAgent, crediting all unresolved subitems raises completeness from 55.66 to 55.69 and coverage from 87.49 to 87.52. $\mathrm{MR}^{+}$ judges whether delivered content suffices, not whether it is faithful to the sources; for systems that deliver generated text, such as Mem0 facts or HiGMem context summaries, coverage can credit content that the sources do not support.

\paragraph{Benchmark design.}
Task extensions, 868 of the 1,187 revisions, add requirements and often temporal or event anchors to the public question, which can make the relevant records easier to locate than under the original wording; results are not reported separately for repaired and extended questions. MCQ accuracy is near ceiling for several systems, and no control measures accuracy from the question and options alone. Coverage eligibility is assigned to whole parent requirements. A parent labeled for insufficiency can thus exclude a subitem with affirmative support. The reversal diagnostic in Appendix~\ref{app:primary_comparisons} mixes opinion shifts with behavioral recurrences and setbacks and does not isolate same-person reversals of polarity; on it, the coverage gain over Flat largely disappears (93.81 versus 93.49), and five of the eight histories give identical mean coverage for the two systems, while completeness remains 8.00 points higher (65.00 versus 57.00).

\paragraph{Method scope and cost.}
Target descriptors are fixed at creation, and the writer does not merge, split, or delete groups. Because association sees at most $k_w$ candidate groups, an opinion whose correct group is not retrieved can start a duplicate group, and an overly broad first descriptor can collect heterogeneous members; neither effect is measured. Units store no explicit holder or time fields, so the reader infers changes of view from the restored originals, and the writer's language model decides whether a later statement corrects an earlier one or expresses a new opinion. Restoration includes the sources of all factual links of a selected unit and delivers complete records without a length cap, and the number of controller calls grows with the size of the bank.

%% file: main.bbl
\begin{thebibliography}{39}
\providecommand{\natexlab}[1]{#1}

\bibitem[{Asai et~al.(2024)Asai, Wu, Wang, Sil, and Hajishirzi}]{asai2024selfrag}
Akari Asai, Zeqiu Wu, Yizhong Wang, Avirup Sil, and Hannaneh Hajishirzi. 2024.
\newblock Self-{RAG}: Learning to retrieve, generate, and critique through self-reflection.
\newblock In \emph{The Twelfth International Conference on Learning Representations}.

\bibitem[{Bagga and Baldwin(1998)}]{bagga1998entity}
Amit Bagga and Breck Baldwin. 1998.
\newblock Entity-based cross-document coreferencing using the vector space model.
\newblock In \emph{36th Annual Meeting of the Association for Computational Linguistics and 17th International Conference on Computational Linguistics, Volume 1}.

\bibitem[{Cao et~al.(2026)Cao, He, and Tan}]{cao2026higmem}
Shuqi Cao, Jingyi He, and Fei Tan. 2026.
\newblock \href {https://aclanthology.org/2026.findings-acl.1690/} {{HiGMem}: A hierarchical and {LLM}-guided memory system for long-term conversational agents}.
\newblock In \emph{Findings of the Association for Computational Linguistics: ACL 2026}, pages 33853--33862. Association for Computational Linguistics.

\bibitem[{Chen et~al.(2026)Chen, Lu, Shen, and Zhang}]{chen2026esmemeval}
Tiantian Chen, Jiaqi Lu, Ying Shen, and Lin Zhang. 2026.
\newblock \href {https://doi.org/10.1145/3774904.3792143} {{ES-MemEval: Benchmarking Conversational Agents on Personalized Long-Term Emotional Support}}.
\newblock In \emph{Proceedings of the ACM Web Conference 2026}, pages 5810--5821.

\bibitem[{Chhikara et~al.(2025)Chhikara, Khant, Aryan, Singh, and Yadav}]{chhikara2025mem0}
Prateek Chhikara, Dev Khant, Saket Aryan, Taranjeet Singh, and Deshraj Yadav. 2025.
\newblock \href {https://arxiv.org/abs/2504.19413} {{Mem0: Building Production-Ready AI Agents with Scalable Long-Term Memory}}.
\newblock \emph{Preprint}, arXiv:2504.19413.

\bibitem[{Conway and Pleydell-Pearce(2000)}]{conway2000construction}
Martin~A. Conway and Christopher~W. Pleydell-Pearce. 2000.
\newblock \href {https://doi.org/10.1037/0033-295X.107.2.261} {{The Construction of Autobiographical Memories in the Self-Memory System}}.
\newblock \emph{Psychological Review}, 107(2):261--288.

\bibitem[{Cormack et~al.(2009)Cormack, Clarke, and Buettcher}]{cormack2009reciprocal}
Gordon~V. Cormack, Charles L~A Clarke, and Stefan Buettcher. 2009.
\newblock \href {https://doi.org/10.1145/1571941.1572114} {{Reciprocal rank fusion outperforms condorcet and individual rank learning methods}}.
\newblock In \emph{Proceedings of the 32nd international ACM SIGIR conference on Research and development in information retrieval}, pages 758--759. ACM.

\bibitem[{Eagly and Chaiken(2007)}]{eagly2007advantages}
Alice~H. Eagly and Shelly Chaiken. 2007.
\newblock \href {https://doi.org/10.1521/soco.2007.25.5.582} {{The Advantages of an Inclusive Definition of Attitude}}.
\newblock \emph{Social Cognition}, 25(5):582--602.

\bibitem[{Fei et~al.(2026)Fei, Song, Zheng, and Yu}]{fei2026memory}
Tianxiang Fei, Mingyang Song, Mao Zheng, and Xiang Yu. 2026.
\newblock \href {https://aclanthology.org/2026.findings-emnlp.1918/} {{Memory Beyond Recall: A Dual-Process Cognitive Memory System for Self-Evolving LLM Agents}}.
\newblock In \emph{Findings of the {A}ssociation for {C}omputational {L}inguistics: {EMNLP} 2026}, pages 40897--40914. Association for Computational Linguistics.

\bibitem[{Guti{\'e}rrez et~al.(2024)Guti{\'e}rrez, Shu, Gu, Yasunaga, and Su}]{gutierrez2024hipporag}
Bernal~Jim{\'e}nez Guti{\'e}rrez, Yiheng Shu, Yu~Gu, Michihiro Yasunaga, and Yu~Su. 2024.
\newblock {HippoRAG}: Neurobiologically inspired long-term memory for large language models.
\newblock In \emph{Advances in Neural Information Processing Systems}, volume~37.

\bibitem[{Hu et~al.(2026)Hu, Zhang, Wei, Han, Tang, Chen, and Wang}]{hu2026clonemem}
Sen Hu, Zhiyu Zhang, Yuxiang Wei, Xueran Han, Zhenheng Tang, Ronghao Chen, and Huacan Wang. 2026.
\newblock \href {https://doi.org/10.18653/v1/2026.acl-long.1549} {{{C}lone{M}em: Benchmarking Long-Term Memory for {AI} Clones}}.
\newblock In \emph{Proceedings of the 64th Annual Meeting of the {A}ssociation for {C}omputational {L}inguistics (Volume 1: Long Papers)}, pages 33571--33602. Association for Computational Linguistics.

\bibitem[{Ji et~al.(2026)Ji, Li, and Hooi}]{ji2026reconstructed}
Shuo Ji, Yibo Li, and Bryan Hooi. 2026.
\newblock \href {https://proceedings.mlr.press/v306/ji26d.html} {{Memory is Reconstructed, Not Retrieved: Graph Memory for {LLM} Agents}}.
\newblock In \emph{Proceedings of the 43rd International Conference on Machine Learning}, volume 306, pages 51423--51444. PMLR.

\bibitem[{Jiang et~al.(2025)Jiang, Hao, Cho, Li, Yuan, Chen, Ungar, Taylor, and Roth}]{jiang2025know}
Bowen Jiang, Zhuoqun Hao, Young-Min Cho, Bryan Li, Yuan Yuan, Sihao Chen, Lyle Ungar, Camillo~J. Taylor, and Dan Roth. 2025.
\newblock Know me, respond to me: Benchmarking {LLMs} for dynamic user profiling and personalized responses at scale.
\newblock In \emph{Second Conference on Language Modeling}.

\bibitem[{Latimer et~al.(2026)Latimer, Boschi, Neeser, Bartholomew, Srivastava, Wang, and Ramakrishnan}]{latimer2026hindsight}
Christopher Latimer, Nicol{\`o} Boschi, Andrew Neeser, Chris Bartholomew, Gaurav Srivastava, Xuan Wang, and Naren Ramakrishnan. 2026.
\newblock \href {https://doi.org/10.18653/v1/2026.acl-demo.27} {{Hindsight: Structured Agent Memory that Retains, Recalls, and Reflects}}.
\newblock In \emph{Proceedings of the 64th Annual Meeting of the {A}ssociation for {C}omputational {L}inguistics (Volume 3: System Demonstrations)}, pages 275--285. Association for Computational Linguistics.

\bibitem[{Liao et~al.(2026)Liao, Wu, Chen, Yu, Liu, Xu, and Wang}]{liao2026reconstruction}
Zirui Liao, Zhengxian Wu, Zhuohong Chen, Yunyao Yu, Xiaoyu Liu, Yifan Xu, and Haoqian Wang. 2026.
\newblock \href {https://aclanthology.org/2026.emnlp-main.1014/} {{From Retrieval to Reconstruction: Constructing Evolvable Cognitive Memory for Long-Term Dialogue}}.
\newblock In \emph{Proceedings of the 2026 Conference on Empirical Methods in Natural Language Processing}, pages 23325--23345. Association for Computational Linguistics.

\bibitem[{Lin et~al.(2026)Lin, Wang, Wang, Jin, Qiao, Li, and Xu}]{lin2026connecting}
Jingjie Lin, Bingbing Wang, Zihan Wang, Zhengda Jin, Weiming Qiao, Jing Li, and Ruifeng Xu. 2026.
\newblock \href {https://doi.org/10.48550/ARXIV.2606.01223} {{Connecting the Dots: Benchmarking Reflective Memory in Long-Horizon Dialogue}}.
\newblock \emph{Preprint}, arXiv:2606.01223.

\bibitem[{Liu(2015)}]{liu2015sentiment}
Bing Liu. 2015.
\newblock \href {https://doi.org/10.1017/cbo9781139084789} {\emph{{Sentiment Analysis: Mining Opinions, Sentiments, and Emotions}}}.
\newblock Cambridge University Press.

\bibitem[{Lu and Li(2025)}]{lu2025dynamic}
Junfeng Lu and Yueyan Li. 2025.
\newblock \href {https://doi.org/10.48550/ARXIV.2510.27418} {{Dynamic Affective Memory Management for Personalized LLM Agents}}.
\newblock \emph{Preprint}, arXiv:2510.27418.

\bibitem[{Maharana et~al.(2024)Maharana, Lee, Tulyakov, Bansal, Barbieri, and Fang}]{maharana2024evaluating}
Adyasha Maharana, Dong-Ho Lee, Sergey Tulyakov, Mohit Bansal, Francesco Barbieri, and Yuwei Fang. 2024.
\newblock \href {https://doi.org/10.18653/v1/2024.acl-long.747} {{Evaluating Very Long-Term Conversational Memory of LLM Agents}}.
\newblock In \emph{Proceedings of the 62nd Annual Meeting of the Association for Computational Linguistics (Volume 1: Long Papers)}, pages 13851--13870. Association for Computational Linguistics.

\bibitem[{Min et~al.(2023)Min, Krishna, Lyu, Lewis, Yih, Koh, Iyyer, Zettlemoyer, and Hajishirzi}]{min2023factscore}
Sewon Min, Kalpesh Krishna, Xinxi Lyu, Mike Lewis, Wen-tau Yih, Pang~Wei Koh, Mohit Iyyer, Luke Zettlemoyer, and Hannaneh Hajishirzi. 2023.
\newblock \href {https://doi.org/10.18653/v1/2023.emnlp-main.741} {{FA}ct{S}core: Fine-grained atomic evaluation of factual precision in long form text generation}.
\newblock In \emph{Proceedings of the 2023 Conference on Empirical Methods in Natural Language Processing}, pages 12076--12100, Singapore. Association for Computational Linguistics.

\bibitem[{{MindMemOS Team}(2026)}]{liang2026mindmemos}
{MindMemOS Team}. 2026.
\newblock \href {https://arxiv.org/abs/2608.12428v1} {{MindMemOS: A Portable and Self-Evolving Memory Operating Layer for AI Agents}}.
\newblock \emph{Preprint}, arXiv:2608.12428v1.

\bibitem[{Nenkova and Passonneau(2004)}]{nenkova2004evaluating}
Ani Nenkova and Rebecca Passonneau. 2004.
\newblock Evaluating content selection in summarization: The pyramid method.
\newblock In \emph{Proceedings of the Human Language Technology Conference of the North {A}merican Chapter of the Association for Computational Linguistics: {HLT-NAACL} 2004}.

\bibitem[{Packer et~al.(2023)Packer, Wooders, Lin, Fang, Patil, Stoica, and Gonzalez}]{packer2023memgpt}
Charles Packer, Sarah Wooders, Kevin Lin, Vivian Fang, Shishir~G. Patil, Ion Stoica, and Joseph~E. Gonzalez. 2023.
\newblock {MemGPT}: Towards {LLMs} as operating systems.
\newblock \emph{arXiv preprint arXiv:2310.08560}.

\bibitem[{Park et~al.(2023)Park, O'Brien, Cai, Morris, Liang, and Bernstein}]{park2023generative}
Joon~Sung Park, Joseph O'Brien, Carrie~Jun Cai, Meredith~Ringel Morris, Percy Liang, and Michael~S. Bernstein. 2023.
\newblock \href {https://doi.org/10.1145/3586183.3606763} {Generative agents: Interactive simulacra of human behavior}.
\newblock In \emph{Proceedings of the 36th Annual ACM Symposium on User Interface Software and Technology}.

\bibitem[{Pontiki et~al.(2016)Pontiki, Galanis, Papageorgiou, Androutsopoulos, Manandhar, AL-Smadi, Al-Ayyoub, Zhao, Qin, De~Clercq, Hoste, Apidianaki, Tannier, Loukachevitch, Kotelnikov, Bel, Jim{\'e}nez-Zafra, and Eryi{\u{g}}it}]{pontiki2016aspect}
Maria Pontiki, Dimitris Galanis, Haris Papageorgiou, Ion Androutsopoulos, Suresh Manandhar, Mohammad AL-Smadi, Mahmoud Al-Ayyoub, Yanyan Zhao, Bing Qin, Orph{\'e}e De~Clercq, V{\'e}ronique Hoste, Marianna Apidianaki, Xavier Tannier, Natalia Loukachevitch, Evgeniy Kotelnikov, Nuria Bel, Salud~Mar{\'i}a Jim{\'e}nez-Zafra, and G{\"u}l{\c{s}}en Eryi{\u{g}}it. 2016.
\newblock \href {https://doi.org/10.18653/v1/S16-1002} {{{S}em{E}val-2016 Task 5: Aspect Based Sentiment Analysis}}.
\newblock In \emph{Proceedings of the 10th {I}nternational {W}orkshop on {S}emantic {E}valuation ({S}em{E}val-2016)}, pages 19--30. Association for Computational Linguistics.

\bibitem[{Qin et~al.(2026)Qin, Li, Song, Yang, Li, Yang, and Zhao}]{qin2026changing}
Yuehan Qin, Li~Li, Linxin Song, Wei Yang, Jiate Li, Yuqing Yang, and Yue Zhao. 2026.
\newblock \href {https://doi.org/10.48550/ARXIV.2606.02976} {{Memory Retrieval for Changing Preferences}}.
\newblock \emph{Preprint}, arXiv:2606.02976v1.
\newblock Accepted at NeurIPS 2026.

\bibitem[{Rasmussen et~al.(2025)Rasmussen, Paliychuk, Beauvais, Ryan, and Chalef}]{rasmussen2025zep}
Preston Rasmussen, Pavlo Paliychuk, Travis Beauvais, Jack Ryan, and Daniel Chalef. 2025.
\newblock Zep: A temporal knowledge graph architecture for agent memory.
\newblock \emph{arXiv preprint arXiv:2501.13956}.

\bibitem[{Roh et~al.(2026)Roh, Jang, Jung, and Kang}]{roh2026clag}
Taeyun Roh, WonJune Jang, Junha Jung, and Jaewoo Kang. 2026.
\newblock \href {https://doi.org/10.18653/v1/2026.findings-acl.824} {{{CLAG}: Adaptive Memory Organization via Agent-Driven Clustering for Small Language Model Agents}}.
\newblock In \emph{Findings of the {A}ssociation for {C}omputational {L}inguistics: {ACL} 2026}, pages 16707--16726. Association for Computational Linguistics.

\bibitem[{Ru et~al.(2024)Ru, Qiu, Hu, Zhang, Shi, Chang, Jiayang, Wang, Sun, Li, Zhang, Wang, Jiang, He, Wang, Liu, Zhang, and Zhang}]{ru2024ragchecker}
Dongyu Ru, Lin Qiu, Xiangkun Hu, Tianhang Zhang, Peng Shi, Shuaichen Chang, Cheng Jiayang, Cunxiang Wang, Shichao Sun, Huanyu Li, Zizhao Zhang, Binjie Wang, Jiarong Jiang, Tong He, Zhiguo Wang, Pengfei Liu, Yue Zhang, and Zheng Zhang. 2024.
\newblock {RAGChecker}: A fine-grained framework for diagnosing retrieval-augmented generation.
\newblock In \emph{Advances in Neural Information Processing Systems 37, Datasets and Benchmarks Track}.

\bibitem[{Sarthi et~al.(2024)Sarthi, Abdullah, Tuli, Khanna, Goldie, and Manning}]{sarthi2024raptor}
Parth Sarthi, Salman Abdullah, Aditi Tuli, Shubh Khanna, Anna Goldie, and Christopher~D. Manning. 2024.
\newblock {RAPTOR}: Recursive abstractive processing for tree-organized retrieval.
\newblock In \emph{The Twelfth International Conference on Learning Representations}.

\bibitem[{Tan et~al.(2025)Tan, Yan, Hsu, Han, Wang, Le, Song, Chen, Palangi, Lee, Iyer, Chen, Liu, Lee, and Pfister}]{tan2025reflective}
Zhen Tan, Jun Yan, I-Hung Hsu, Rujun Han, Zifeng Wang, Long Le, Yiwen Song, Yanfei Chen, Hamid Palangi, George Lee, Anand~Rajan Iyer, Tianlong Chen, Huan Liu, Chen-Yu Lee, and Tomas Pfister. 2025.
\newblock \href {https://doi.org/10.18653/v1/2025.acl-long.413} {{In Prospect and Retrospect: Reflective Memory Management for Long-term Personalized Dialogue Agents}}.
\newblock In \emph{Proceedings of the 63rd Annual Meeting of the {A}ssociation for {C}omputational {L}inguistics (Volume 1: Long Papers)}, pages 8416--8439. Association for Computational Linguistics.

\bibitem[{Trivedi et~al.(2023)Trivedi, Balasubramanian, Khot, and Sabharwal}]{trivedi2023interleaving}
Harsh Trivedi, Niranjan Balasubramanian, Tushar Khot, and Ashish Sabharwal. 2023.
\newblock Interleaving retrieval with chain-of-thought reasoning for knowledge-intensive multi-step questions.
\newblock In \emph{Proceedings of the 61st Annual Meeting of the Association for Computational Linguistics (Volume 1: Long Papers)}.

\bibitem[{Wu et~al.(2025)Wu, Wang, Yu, Zhang, Chang, and Yu}]{wu2025longmemeval}
Di~Wu, Hongwei Wang, Wenhao Yu, Yuwei Zhang, Kai-Wei Chang, and Dong Yu. 2025.
\newblock {LongMemEval}: Benchmarking chat assistants on long-term interactive memory.
\newblock In \emph{The Thirteenth International Conference on Learning Representations}.

\bibitem[{Xu et~al.(2025)Xu, Liang, Mei, Gao, Tan, and Zhang}]{xu2025amem}
Wujiang Xu, Zujie Liang, Kai Mei, Hang Gao, Juntao Tan, and Yongfeng Zhang. 2025.
\newblock \href {https://doi.org/10.52202/085713-0593} {{A-Mem: Agentic Memory for LLM Agents}}.
\newblock In \emph{Advances in Neural Information Processing Systems}, volume 38, Main Conference, pages 17577--17604. Curran Associates, Inc.

\bibitem[{Yao et~al.(2023)Yao, Zhao, Yu, Du, Shafran, Narasimhan, and Cao}]{yao2023react}
Shunyu Yao, Jeffrey Zhao, Dian Yu, Nan Du, Izhak Shafran, Karthik Narasimhan, and Yuan Cao. 2023.
\newblock {ReAct}: Synergizing reasoning and acting in language models.
\newblock In \emph{The Eleventh International Conference on Learning Representations}.

\bibitem[{Ye et~al.(2026)Ye, Li, Yang, Huang, Nie, Yao, and Zhan}]{ye2026memweaver}
Juexiang Ye, Xue Li, Xinyu Yang, Chengkai Huang, Lanshun Nie, Lina Yao, and Dechen Zhan. 2026.
\newblock \href {https://doi.org/10.18653/v1/2026.findings-acl.630} {{{M}em{W}eaver: Weaving Hybrid Memories for Traceable Long-Horizon Agentic Reasoning}}.
\newblock In \emph{Findings of the {A}ssociation for {C}omputational {L}inguistics: {ACL} 2026}, pages 12928--12956. Association for Computational Linguistics.

\bibitem[{Zhang et~al.(2026)Zhang, Zhang, Ahmed, Jiang, Kumar, Sun, Lin, Sharma, Oraby, Colak, Aly, Kumar, Liu, and Dong}]{zhang2025assomem}
Kai Zhang, Xinyuan Zhang, Ejaz Ahmed, Hongda Jiang, Caleb Kumar, Kai Sun, Zhaojiang Lin, Sanat Sharma, Shereen Oraby, Aaron Colak, Ahmed Aly, Anuj Kumar, Xiaozhong Liu, and Xin~Luna Dong. 2026.
\newblock \href {https://proceedings.iclr.cc/paper_files/paper/2026/hash/a921f335253add9996d5175ad30896ec-Abstract-Conference.html} {{AssoMem: Scalable Memory QA with Multi-Signal Associative Retrieval}}.
\newblock In \emph{The Fourteenth International Conference on Learning Representations}.

\bibitem[{Zhang et~al.(2020)Zhang, Kishore, Wu, Weinberger, and Artzi}]{zhang2020bertscore}
Tianyi Zhang, Varsha Kishore, Felix Wu, Kilian~Q. Weinberger, and Yoav Artzi. 2020.
\newblock \href {https://openreview.net/forum?id=SkeHuCVFDr} {{BERTScore: Evaluating Text Generation with BERT}}.
\newblock In \emph{International Conference on Learning Representations}.

\bibitem[{Zhong et~al.(2024)Zhong, Guo, Gao, Ye, and Wang}]{zhong2024memorybank}
Wanjun Zhong, Lianghong Guo, Qiqi Gao, He~Ye, and Yanlin Wang. 2024.
\newblock {MemoryBank}: Enhancing large language models with long-term memory.
\newblock In \emph{Proceedings of the AAAI Conference on Artificial Intelligence}, volume~38.

\end{thebibliography}
